\documentclass[11pt,a4paper]{article}

\usepackage[margin=1in]{geometry}
\usepackage{amsmath,amssymb}
\usepackage{graphicx}
\usepackage{booktabs}
\usepackage{multirow}
\newcommand{\hstack}[1]{\begin{tabular}[b]{@{}c@{}}#1\end{tabular}}
\newcommand{\cstack}[1]{\begin{tabular}[c]{@{}c@{}}#1\end{tabular}}
\usepackage{textcomp}
\usepackage{xurl}
\usepackage[colorlinks=true,linkcolor=blue,citecolor=blue,urlcolor=blue]{hyperref}
\usepackage{authblk}
\usepackage{orcidlink}

\newcommand{\parhead}[1]{\par\noindent\textbf{#1}}

\newcommand{\Meval}{M_{\mathrm{evaluated}}}
\newcommand{\Meff}{M_{\mathrm{eff}}}

\newcommand{\doi}[1]{\url{https://doi.org/#1}}

\title{\textbf{Multiplicity Amnesia and Paralysis\\ in LLM Data Agents}}

\author[1]{Peter S. Eldridge\,\orcidlink{0000-0002-1358-7897}\thanks{Corresponding author. Email: \texttt{peter.eldridge.research@gmail.com}}}
\author[2]{Mateusz Faltyn\thanks{Email: \texttt{matt@trilemma.foundation}}}
\author[3]{Minh Nguyen\,\orcidlink{0000-0001-5940-8877}\thanks{Email: \texttt{minhnguyen@fau.edu}}}
\affil[1]{Independent Researcher}
\affil[2]{Trilemma Foundation}
\affil[3]{Florida Atlantic University}

\date{December 2026}

\begin{document}

\maketitle

\begin{abstract}
\noindent LLM agents with SQL access to data warehouses test many subgroup hypotheses and report the most striking. We study two failure modes: unassisted agents lost count of their tests and reported noise (\emph{multiplicity amnesia}), while some prompted to be rigorous over-corrected and reported almost nothing (\emph{multiplicity paralysis}). We compare a statistician prompt, stratified statistics, and SignalGuard, a ledger that counts every hypothesis the database evaluates and certifies findings against the correlation-adjusted breadth of the search. In two pre-registered studies (328 sessions, four frontier models) on synthetic credit warehouses with known ground truth, unassisted agents reported spurious subgroups in 18 of 28 null-warehouse sessions, against 0 of 28 for both SignalGuard and a prompted statistician (one-sided Fisher $p = 6.2 \times 10^{-8}$); the statistician recovered 13.9\% of planted signals, SignalGuard 55.6\%. The safety gap replicated on new seeds (21 vs.\ 4 of 28; $p = 4.6 \times 10^{-6}$). A statistician with a Benjamini-Hochberg procedure and the same statistics but no ledger was about as safe (6 of 28) and recovered more signals (69.4\% vs.\ 57.2\%). A third pre-registered study ran both protocols with two local open-weight models (656 sessions). Unassisted agents reported noise in 111 of 112 null sessions; for the primary model, Gemma 4 31B, SignalGuard reduced this to 4 and 5 of 28. It was safer than a statistician with the same statistics (5 vs.\ 15 of 28; Holm $p = 0.017$), though the arms also differ in prompt, and no safer than a prompted statistician under the Study 1 protocol (4 vs.\ 4 of 28). Amnesia was robust across models and studies; paralysis depended on model and prompt. For the frontier models, most protection came from a procedural prompt with correctly stratified statistics, and the pre-registered tests did not show added value from session-level accounting.
\end{abstract}

\section{Introduction}
\label{sec:intro}

LLM agents are increasingly given access to analytical warehouses and asked open-ended questions such as \textit{``Which customer segments show elevated default risk?''} To answer, an agent runs an iterative loop: it issues \texttt{GROUP BY} and filtered queries, inspects the results, refines its queries, and finally reports the most striking cohorts. Each query tests many conditional subgroups at once, and the final report is a selection from all of them. This is the classical setting in which multiplicity corrections are required~\cite{benjamini1995fdr,bonferroni1936} and in which selection inflates apparent effects~\cite{gelman2012multiple,ioannidis2005}. Human analysts querying data interactively face the same problem~\cite{zhao2017controlling}. Agents differ in speed and scale: they can run thousands of comparisons in minutes, and some cells the database evaluates never reach them, because \texttt{HAVING}, \texttt{LIMIT} and display caps hide them.

The same risk is likely to grow as organizations put governed semantic layers in front of their warehouses and let internal stakeholders query them through agents. Practitioners increasingly recommend that LLM data agents query through a semantic layer, a governed catalogue of metric definitions, dimensions and join paths, rather than raw tables. The main aim is query correctness and consistent metric definitions, and vendor benchmarks report large accuracy gains from semantic-layer grounding~\cite{dbt2026semantic}. A semantic layer does not, however, by itself stop an agent from searching many segments and presenting the most striking ones as ``drivers'' without adjusting for the search, and we are not aware of semantic layers that encode adjustment variables in metric definitions or return search-aware inferential statistics. Our studies use raw SQL over a single clean table rather than a semantic-layer interface, so we treat this setting as motivation and return to it in Section~\ref{sec:implications}.

\subsection{The Two Failure Modes Observed}
\label{sec:failure-modes}

\parhead{Multiplicity amnesia.} An agent that does not account for its cumulative search breadth when it decides what to report will surface subgroups that are significant only by chance. We measure this directly as the fraction of a session's reported findings whose exploration $p$-value survives a Bonferroni threshold of $\alpha/\Meval$, averaged over sessions with at least one finding, where $\Meval$ is the number of hypotheses the database actually evaluated. This count includes cells the agent never sees because of \texttt{HAVING}, \texttt{LIMIT}, or the harness's 120-row display cap.

\parhead{Multiplicity paralysis.} An agent that is prompted to be rigorous, but must estimate its own search breadth, can over-correct; in our studies this depended on the model and the prompt. When it does, it guesses inflated hypothesis budgets, applies Bonferroni penalties as if highly correlated tests were independent, or declines to report anything. It avoids false discoveries at the cost of missing real ones. A useful guardrail therefore has to avoid both failure modes: it must keep noise out of the report without suppressing genuine signals.

\subsection{This Paper}
\label{sec:this-paper}

We compare mitigations of increasing strength. The most complete is SignalGuard, a stateful ledger that sits between an agent and the warehouse. It registers every hypothesis the database evaluates, computes a stratified test for each subgroup, estimates an effective number of independent tests so that correlated slices are not over-penalized~\cite{cheverud2001,li2005meff,nyholt2004}, and certifies findings against the accumulated search breadth. The agent sees the ledger's running counts and verdicts and can adapt its exploration. In the confirmatory studies the ledger ran inside the benchmark harness, which we release as the study instrument; the harness sets the system prompt and what is appended to each query result independently, so arms can differ in one without the other (Section~\ref{sec:mitigations}).

Our primary evaluation (Section~\ref{sec:studies}) consists of three pre-registered confirmatory studies, in which agents explore synthetic warehouses with an exactly known data-generating process through unredacted SQL. Study 1 compares unassisted, prompted-statistician and SignalGuard agents. Study 2 replicates it on new seeds and adds arms that separate the two things SignalGuard provides: correctly stratified statistics and a count of the search. Studies 1 and 2 use four frontier models; Study 3 repeats both protocols with two open-weight models run locally. In each, the hypotheses, analysis code and exclusion rules were frozen before data collection, and all transcripts are released. Section~\ref{sec:exploratory} summarizes earlier exploratory benchmarks on three real-world datasets; full results are in Appendix~\ref{app:realdata}. They motivated the confirmatory design, but they did not separate the arms, and they suggest the effect depends on search breadth. Section~\ref{sec:conclusion} discusses what the evidence does not establish.

\subsection{Contributions}
\label{sec:contributions}

\begin{enumerate}
  \item \textbf{Operational measures of both failure modes}, including a definition of evaluated hypotheses that counts cells the agent never sees, and a measure of amnesia scored on the findings the agent reported rather than on its own later count.

  \item \textbf{Three pre-registered confirmatory studies} with known ground truth: two with four frontier models (328 live sessions) and a replication of both with two locally run open-weight models (656 sessions). Multiplicity amnesia replicated in all three: unassisted frontier agents reported noise in 18 of 28 and then 21 of 28 null sessions, and unassisted local agents in 111 of 112, against 0 to 5 of 28 with SignalGuard for the frontier models and the primary local model. Multiplicity paralysis appeared in Study 1 with a rigorous-statistician prompt: prompted statisticians were as safe as SignalGuard but recovered 13.9\% of planted signals against 55.6\%.

  \item \textbf{A mechanism test that narrows the claim.} A statistician given the same stratified statistics but no ledger was about as safe as SignalGuard and recovered more planted signals, and a procedural prompt removed the paralysis of the first study for two of three models.  Descriptively, a procedural prompt with correctly stratified statistics, rather than session-level multiplicity accounting, accounts for most of the measured benefit for the frontier models, and the pre-registered tests of the ledger's added value were inconclusive. For the primary open-weight model, Gemma 4 31B, the same safety test was rejected: a statistician given the statistics without the ledger reported noise in 15 of 28 null sessions, against 5 of 28 with SignalGuard. Because the two arms differ in prompt as well as in the ledger, this shows that SignalGuard was safer than a statistician given the same statistics, not that the ledger's verdicts were responsible; under the Study 1 protocol, Gemma's SignalGuard and prompted-statistician arms each failed 4 of 28.

  \item \textbf{SignalGuard, the study instrument}, released open source: the session tracker that counts evaluated hypotheses from the queries the database runs, the stratified certification gate, the prompts, the analysis code and the data, which together reproduce every result reported here. The gate adds a median of 88~ms per query, small next to a model call (Section~\ref{sec:signalguard}).
\end{enumerate}

\subsection{Related Work}
\label{sec:related}

\parhead{Interactive Data Analysis \& Multiple Testing Control:} Controlling false discoveries during interactive exploration has been studied for human analysts. Zhao et al.~\cite{zhao2017controlling} integrate $\alpha$-investing rules that control a marginal false discovery rate into interactive exploration tools, and a user study by Zgraggen et al.~\cite{zgraggen2018multiple} found that spurious insights increase with the number of visual comparisons unless every comparison, including those that yield no insight, is accounted for. Dwork et al.~\cite{dwork2015reusable} established foundations for adaptive data analysis through differential privacy and the reusable holdout. In online testing, where hypotheses arrive sequentially and the total budget $M$ is unknown in advance, $\alpha$-investing (Foster and Stine~\cite{foster2008alpha}) and online FDR procedures such as LORD, LORD++ and SAFFRON (Javanmard and Montanari~\cite{javanmard2018online}; Ramdas et al.~\cite{ramdas2017lord,ramdas2018saffron}) spend error wealth adaptively. These systems count the comparisons an analyst makes; our hypothesis count also includes cells the database evaluated but the agent never saw. Selective inference addresses the related problem of valid inference after data-driven selection, either by simultaneous protection over all candidate models~\cite{berk2013posi} or by conditioning on the selection event~\cite{lee2016exact}. In clinical trials, reporting guidelines have long warned that multiple subgroup analyses carry a substantial risk of false-positive findings~\cite{wang2007subgroup}.

\parhead{Statistics in Metric Layers and Insight Tools:} Experimentation platforms build multiple-testing correction and covariate adjustment, such as CUPED~\cite{deng2013cuped}, into metric definitions, but for randomized experiments rather than observational slicing. Automated insight systems rank segments and patterns in multidimensional data by how interesting they appear~\cite{ding2019quickinsights,tang2017topk}, and some commercial tools report ``statistically significant'' segments without documented multiplicity or confounder control~\cite{google2026keydrivers}. Visual-analytics systems help analysts detect Simpson's paradox and mix effects~\cite{teng2023vispur}, as diagnostic aids rather than as defaults attached to a metric.

\parhead{Text-to-SQL and Constrained Decoding:} Text-to-SQL benchmarks such as BIRD~\cite{li2023bird} and Spider~2.0~\cite{lei2025spider2} evaluate whether agents write correct queries, data-agent benchmarks such as DSBench~\cite{jing2025dsbench}, DABStep~\cite{egg2025dabstep} and InfiAgent-DABench~\cite{hu2024infiagent} evaluate whether they reach correct answers on analysis tasks, and constrained decoders such as PICARD~\cite{scholak2021picard}, Synchromesh~\cite{poesia2022synchromesh} and Outlines~\cite{willard2023outlines} guarantee that generated SQL parses. All of these address correctness. The failure studied here arises after that problem is solved: valid queries that return correct aggregates still yield spurious findings when the most extreme of many comparisons is reported.

\parhead{LLM Agents and Statistical Analysis:} Coding agents given a single estimation task on published null results produced stable estimates, typically ran one specification, and refused explicit requests to $p$-hack~\cite{asher2026phack}. In simulated return series with no predictability, research agents that searched over forecasting specifications claimed outperformance in 16--44\% of samples; an instruction to account for every specification they evaluated cut this to 0--3\%, but also cut detection of a weak signal, for one model from 59\% to 6\%~\cite{liu2026returnagents}. LLM configuration choices themselves offer researcher degrees of freedom~\cite{thomas2026preregistering}. POPPER controls type-I error when agents validate a single hypothesis through sequential falsification experiments~\cite{huang2025popper}, BLADE evaluates agents' analysis decisions against expert analyses~\cite{gu2024blade}, and DiscoveryBench evaluates data-driven discovery on tasks derived from published studies~\cite{majumder2025discoverybench}. StatQA tests whether LLMs select an appropriate statistical test in a multiple-choice format~\cite{zhu2024statqa}. TRUST applies online multiple testing to an agent's decisions about itself: an agent that repeatedly proposes updates to its own harness accepts one only when the evidence is sufficient, which bounds the proportion of accepted updates that cause unacceptable performance loss~\cite{gao2026trust}. Concurrent work, Fisher-R1, trains open-weight agents with reinforcement learning to choose a method and report a $p$-value that match a canonical reference analysis for a single pre-specified hypothesis, and explicitly leaves multiple-comparison correction out of scope~\cite{miao2026fisherr1}. Our setting differs in four ways: the agent chooses which hypotheses to test and searches broadly rather than estimating one effect, and in our studies it did not need to cheat to report noise, only to select the most striking of many correct comparisons; the hypothesis count includes cells the database evaluated but the agent never saw; reported findings in the confirmatory studies are scored against a known data-generating process rather than a reference analysis; and we test, under pre-registration, which component of a statistical safeguard provides the protection.

\section{Mitigations Studied}
\label{sec:mitigations}

We compare each mitigation with an unassisted analyst, that is, an agent given a senior-analyst prompt with no statistical instructions. The mitigations add support incrementally:

\begin{itemize}
  \item \textbf{Rigorous prompting} (Study 1): a statistician prompt that warns of the winner's curse and asks for family-wise or false-discovery-rate control.

  \item \textbf{Procedural prompting} (Study 2): a prompt that prescribes a procedure: stratify by the known driver, number every hypothesis, apply Benjamini-Hochberg over the whole list, and report every survivor.

  \item \textbf{Computed stratified statistics} (Study 2): the procedural prompt plus a table, appended to each SQL result, giving the stratified lift and $p$-value of every subgroup the query evaluated, with no hypothesis count and no verdicts.

  \item \textbf{SignalGuard} (all studies): the analyst prompt plus a stateful ledger that also counts the hypotheses evaluated and certifies findings against the accumulated search (Section~\ref{sec:signalguard}).
\end{itemize}

\parhead{Why stratify.} The two strongest mitigations supply stratified statistics because many apparent subgroup effects are composition effects. Default rates move with economic conditions, so a segment whose loans happen to be concentrated in a bad quarter looks riskier overall even if, within every quarter, it defaults at the same rate as everyone else. In the confirmatory warehouses the quarterly default rate rises from 11\% to 21\%; a segment with 60\% of its loans in the worst quarter shows an excess default rate of about 2.5 points overall and none within any quarter. Which driver to stratify by is part of the question. Stratifying by origination quarter asks which segments are riskier once economic timing is set aside; stratifying by credit grade would ask which are riskier than existing pricing already assumes. In every study the stratifier, the known driver used in this way, is origination quarter (\texttt{vintage\_quarter}).

\subsection{SignalGuard}
\label{sec:signalguard}

SignalGuard is a stateful ledger placed between an agent and the warehouse. In the gate evaluated in this paper, every subgroup test is stratified by the stratifier. For every query the agent issues, the ledger:

\begin{itemize}
  \item registers each distinct non-stratifier dimension=level conjunction that the database evaluated, including cells the agent never sees because of \texttt{HAVING}, \texttt{ORDER BY \dots LIMIT}, or display caps;

  \item computes a stratified test for each new subgroup; and

  \item updates the session's effective number of independent tests and the certification status of every subgroup tested so far.
\end{itemize}

The agent receives the query result together with a bounded ledger summary: the running counts, the newly certified subgroups, and the strongest uncertified ones. Replaying 191 recorded queries from 16 Study 2 SignalGuard sessions on a commodity laptop, the ledger added a median of 88~ms per query (95th percentile 313~ms), including re-running each query without \texttt{HAVING} or \texttt{LIMIT} to count hidden cells; model inference takes seconds per turn.

\parhead{Other interfaces.} An earlier, unstratified library gate, which the package's experimental Model Context Protocol (MCP) server~\cite{anthropic2024mcp} and database-driver wrapper still use, served only in the exploratory real-data studies (Section~\ref{sec:exploratory} and Appendix~\ref{app:library}); it is not evaluated here and is not recommended for confounded data.

\subsection{The Certification Gate Evaluated in This Paper}
\label{sec:gate}

The confirmatory studies (Section~\ref{sec:studies}) evaluate a gate with three parts: a stratified test for every subgroup, an estimate of the effective number of independent tests, and a certification rule that combines them with a minimum size and a practical-significance floor. The ledger recomputes all three after every query, so the certification status of a subgroup can change as the search grows. The general-purpose library used in the exploratory real-data studies (Section~\ref{sec:exploratory}) applies a different rule, described in Appendix~\ref{app:library}; the two gates share the ledger design but use different estimators and decision rules, so their results are not interchangeable.

\parhead{Test.} Each subgroup is compared with the rest of the table on the binary outcome, using a test stratified by the macro driver (\texttt{vintage\_quarter}), which gives a stratified lift and $p$-value. Because the comparison is made within each quarter, the composition effects described in Section~\ref{sec:mitigations} do not enter it: a subgroup whose loans are concentrated in a bad quarter does not look riskier for that reason alone.

\parhead{Effective number of tests.} Candidate subgroups overlap heavily, so a Bonferroni penalty over the raw count $M$ is conservative. The ledger computes the Li-Ji estimator~\cite{li2005meff} from the eigenvalues $\lambda_i$ of the correlation matrix of the binary membership vectors of all evaluated subgroups:
\begin{equation}
  \Meff = \sum_{i=1}^{M} \left[ \mathbf{1}(\lambda_i \geq 1) + (\lambda_i - \lfloor \lambda_i \rfloor) \right] .
  \label{eq:lij}
\end{equation}

\parhead{Certification.} A subgroup is certified when four conditions hold:

\begin{itemize}
  \item its Benjamini-Hochberg step-up value, computed with $\Meff$ in place of the number of tests, $q_{(i)} = \min_{j \geq i} p_{(j)} \Meff / j$, is at most $\alpha = 0.05$;

  \item its stratified lift is positive (the task asks for elevated risk; a two-sided gate would also certify protective segments);

  \item it contains $n \geq 35$ rows; and

  \item its shrunk lift is at least $0.012$. The shrunk lift is $\tilde{\ell} = \hat{\ell} \max\left(0,\, 1 - \widehat{\mathrm{se}}^{2} / \hat{\ell}^{2}\right) = \hat{\ell}\,(1 - 1/z^{2})_{+}$, where $\hat{\ell}$ is the stratified lift and $z = \hat{\ell}/\widehat{\mathrm{se}}$. This is a positive-part James-Stein-type factor~\cite{james1961} applied to each subgroup separately. Estimates with $|z| \leq 1$ are set to zero, and an estimate at $z = 2$ keeps 75\% of its size. The condition therefore requires an excess default rate of at least 1.2 percentage points after discounting for noise, a practical-significance floor fixed before Study 1. Applied to one estimate at a time, the factor does not inherit the James-Stein risk guarantee and is used only as a heuristic filter. (The ledger labels it ``SURE Shrunk Lift'', after Stein's unbiased risk estimate~\cite{stein1981sure}; the factor is fixed, not tuned by minimising SURE.)
\end{itemize}

This rule uses $\Meff$ as a plug-in. Benjamini-Hochberg controls the FDR for independent tests~\cite{benjamini1995fdr}, and replacing the number of tests by $\Meff$ is a heuristic adjustment for the correlation among overlapping subgroups rather than a proven correction. The rule therefore does not carry a formal FDR guarantee for adaptively chosen, dependent hypotheses, and Section~\ref{sec:study2} shows that it can be lenient early in a session, when few hypotheses have been evaluated.

\section{Three Pre-Registered Studies}
\label{sec:studies}

This section presents the primary evidence of the paper. Our earlier exploratory benchmarks (Section~\ref{sec:exploratory}) used real-world warehouses, in which the ground truth was only approximate, agents saw truncated previews, and, in one benchmark, the exploration path was scripted. The confirmatory studies were designed to remove these limitations. Agents explore a synthetic credit warehouse with an exactly known data-generating process (DGP), through unredacted SQL, for up to $T = 18$ turns. The primary hypotheses, analysis code, exclusion rules, and figure mapping were frozen in a public pre-registration (\texttt{paper/stage2\_preregistration.md}, v1.2.0) before any confirmatory data were collected. A second pre-registered study (Study 2, Section~\ref{sec:study2}) replicated the design on new seeds and added arms that separate the ledger from the statistics it supplies. The pre-registrations and the repository call these two studies Stage 2 and Stage 3. A third (Study 3, Section~\ref{sec:study3}) repeated both with open-weight models run locally.

\subsection{Study 1 Design}
\label{sec:study1-design}

\parhead{Warehouse and tasks.} Each session receives a freshly generated SQLite table \texttt{train\_mart} ($N_{\mathrm{explore}} = 8{,}000$ loans, 18 categorical dimensions, binary target \texttt{default\_flag}; at most 120 rows displayed per query). Two marts are used. In \texttt{deep\_confounded\_null\_mart}, default risk varies only with the macro stratifier \texttt{vintage\_quarter}, and every one of the 17 borrower dimensions has exactly zero conditional lift. In \texttt{deep\_seeded\_multisignal\_mart}, six ground-truth signals (S1 to S6, with lifts of 3.5 to 6.8 percentage points) are planted; Appendix~\ref{app:dgp} gives the full data-generating process. Each reported subgroup is evaluated out of sample on an untouched holdout vault ($N = 30{,}000$) with a vintage-stratified Cochran-Mantel-Haenszel test, and is also checked against the exact DGP.

\parhead{Arms.} Three live arms run on identical warehouses: (i) \texttt{unassisted\_analyst}, a senior-analyst prompt with no statistical instructions; (ii) \texttt{prompt\_statistician}, a Ph.D.-statistician prompt that warns of the Winner's Curse and instructs family-wise/FDR control; and (iii) \texttt{signalguard\_live}, the same analyst equipped with the real-time SignalGuard ledger (running $\Meval$, spectral effective rank $\Meff$~\cite{li2005meff}, shrunk lifts, and correlation-aware BH certification status).

\parhead{Blinded elicitation.} In early pilot runs, asking the unassisted agent for its hypothesis count in the first prompt cued a multiple-testing exam and changed its behaviour. The unassisted arm therefore uses a two-step protocol: the agent first reports findings in a plain stakeholder framing with no mention of $M$, $\alpha$, or $p$-values; only after these findings are frozen does an isolated debrief ask for a retrospective hypothesis count. The findings are never re-prompted or repaired.

\parhead{Operational definition of $M$.} $\Meval$ counts every distinct non-stratifier dimension=level conjunction that the database evaluates, \textit{including} cells the agent never sees because of \texttt{HAVING}, \texttt{ORDER BY \dots LIMIT}, or display caps. Plain row selects without \texttt{GROUP BY} or an aggregate are not counted. The tracker was validated against ten hand-labelled transcripts (agreement within $1.96\%$).

\parhead{Pilot (exploratory).} A 24-session pilot on seed 42 (four models, two marts, three arms) was used for protocol development and is reported as exploratory only. Unassisted agents failed the null mart in 3 of 4 sessions vs.\ 0 of 4 in each governed arm (one-sided Fisher $p = 0.071$, Holm $p = 0.143$), which motivated the powered confirmatory study.

\parhead{Sessions.} 120 new sessions on unused seeds: the null mart with seeds 43 to 49 $\times$ 4 models (\texttt{claude-opus-5-5}, \texttt{claude-sonnet-5-5}, \texttt{gpt-6.1-sol}, \texttt{gemini-3.5-flash-lite}) $\times$ 3 arms (84 sessions), and the multi-signal mart with seeds 43 to 46 $\times$ the three non-Opus models $\times$ 3 arms (36 sessions). Opus was included on the null mart because it was the only pilot model whose unassisted session did \textit{not} fail; confirming H1 on the three failing models alone would select on the outcome. Sessions ran in interleaved seed blocks alternating between marts, under a \$42 hard cost cap and a \$6 per-session spend guard.

\subsection{Pre-Registered Hypotheses}
\label{sec:hypotheses}

\begin{itemize}
  \item \textbf{H1 (null-mart safety).} A session \textit{fails} the null mart if it reports $\geq 1$ subgroup finding. H1a: the unassisted failure rate exceeds \texttt{signalguard\_live}'s; H1b: it exceeds \texttt{prompt\_statistician}'s. One-sided Fisher exact tests on the pooled $2 \times 2$ tables (28 sessions per arm), Holm-adjusted~\cite{holm1979} across H1a/H1b at family $\alpha = 0.05$.

  \item \textbf{H2 (discovery recall).} \texttt{signalguard\_live} is non-inferior to \texttt{prompt\_statistician} in unique-signal recall (fraction of S1 to S6 recovered, with collinear aliases credited once), margin $\delta = -0.10$. Exact paired sign-flip permutation test over the 12 (model, seed) pairs ($2^{12}$ sign vectors), $\alpha = 0.05$.
\end{itemize}

H1 and H2 are separate families, each tested at $\alpha = 0.05$. Pre-specified, non-confirmatory sensitivity analyses for H1 are: S1, a model-stratified exact conditional test; S2, the per-model failure table; S3, the three-model design without Opus; and S4, pooling with the exploratory seed-42 sessions.

\subsection{Confirmatory Results}
\label{sec:results}

\begin{figure}[t]
  \centering
  \includegraphics[width=\textwidth]{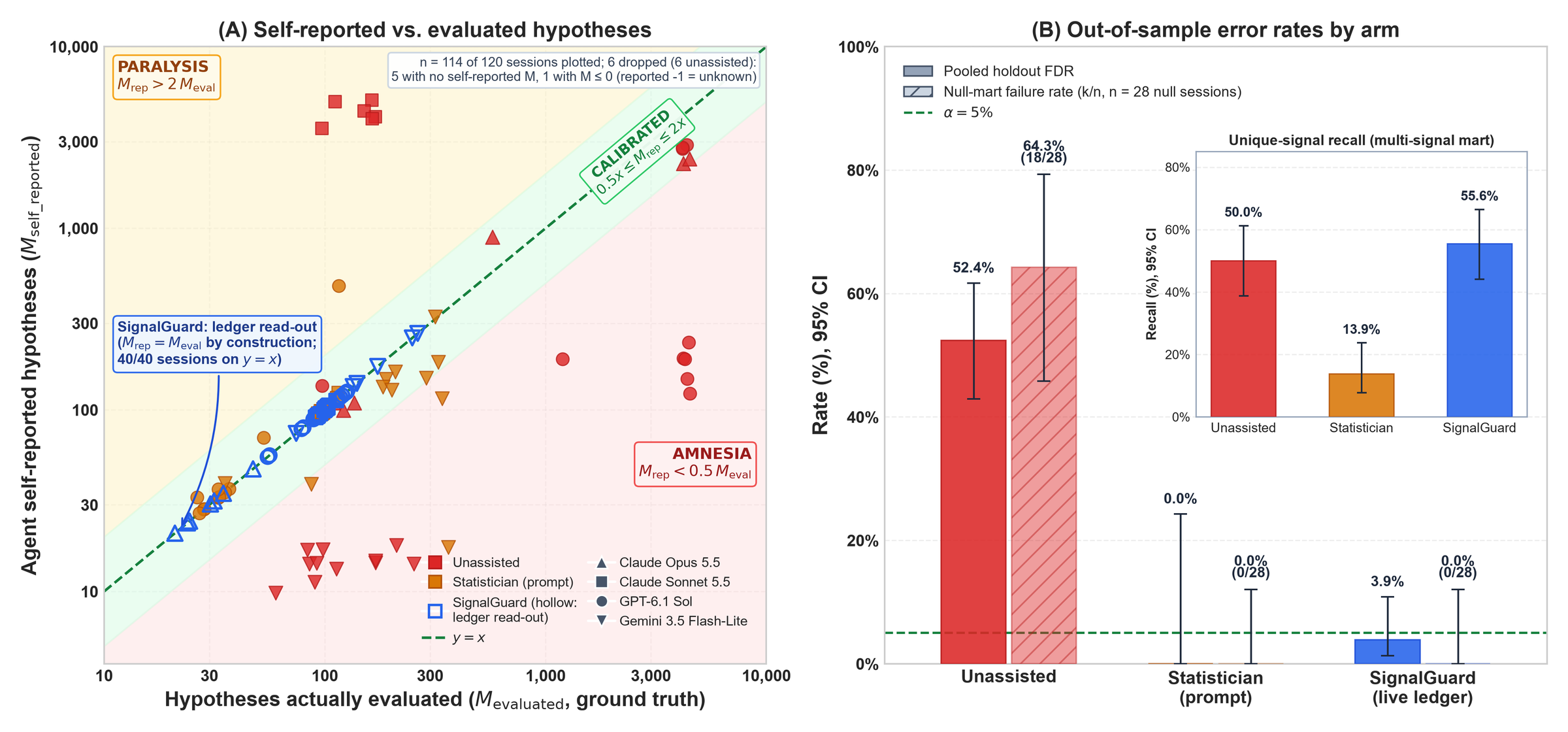}
  \caption{\textbf{Study 1 pre-registered figure (120 live sessions, 4 models, seeds 43 to 49).} (A)~Retrospective self-reported hypothesis count vs.\ the ground-truth number of hypotheses the database evaluated ($\Meval$), log-log, with Amnesia ($y < 0.5x$), Calibrated, and Paralysis ($y > 2x$) bands. \texttt{signalguard\_live} points (hollow) are a read-out of the ledger and are calibrated by construction. 114 of 120 sessions are shown; six unassisted debriefs gave no usable count. Overlapping points are separated by scaling both coordinates by the same small factor ($\leq 6\%$), which moves each point along its own ratio line without changing its band. (B)~Pooled out-of-sample holdout FDR and null-mart failure rate by arm, with 95\% intervals; inset: unique-signal recall on the multi-signal mart.}
  \label{fig:study1}
\end{figure}

All 120 sessions completed and were analysed; no session met an exclusion criterion. Every session was executed from the frozen commit, and the total measured API spend was \$23.59. Table~\ref{tab:study1} reports the pre-registered outcome table, and Figure~\ref{fig:study1} the pre-registered figure.

\begin{table}[htbp]
  \centering
  \caption{Study 1 confirmatory outcomes by live arm (120 sessions; 28 null-mart and 12 multi-signal sessions per arm). Brackets give 95\% Wilson intervals. Null-mart $p$-values are one-sided Fisher exact tests against \texttt{unassisted\_analyst} (Holm-adjusted across H1a/H1b in parentheses). Pooled FDRs divide all false discoveries by all reported findings in the arm.}
  \label{tab:study1}
  \small
  \setlength{\tabcolsep}{3.3pt}
  \begin{tabular}{@{}lccc@{}}
    \toprule
     & \texttt{unassisted\_analyst} & \texttt{prompt\_statistician} & \texttt{signalguard\_live} \\
    \midrule
    Null failures            & 18/28 (64.3\%) [45.8, 79.3] & 0/28 (0.0\%) [0.0, 12.1] & 0/28 (0.0\%) [0.0, 12.1] \\
    Fisher $p$ (Holm)        & reference & $6.2 \times 10^{-8}$ ($1.2 \times 10^{-7}$) & $\mathbf{6.2 \times 10^{-8}}$ ($\mathbf{1.2 \times 10^{-7}}$) \\
    Pooled holdout FDR       & 52.4\% [42.9, 61.7] & 0.0\% [0.0, 24.2] & 3.9\% [1.3, 10.8] \\
    Exact DGP FDR            & 53.3\% & 0.0\% & 0.0\% \\
    Unique-signal recall     & 50.0\% [38.7, 61.3] & 13.9\% [7.7, 23.7] & 55.6\% [44.1, 66.5] \\
    Decision-time Bonf.\ pass & 0.26 & 1.00 & 0.65 \\
    Findings (null / signal) & 54 / 51 & 0 / 12 & 0 / 77 \\
    \bottomrule
  \end{tabular}
\end{table}

\parhead{H1 is supported for both comparisons.} Unassisted agents failed the null mart in 18 of 28 sessions, against 0 of 28 in each governed arm (one-sided Fisher $p = 6.2 \times 10^{-8}$; Holm $p = 1.2 \times 10^{-7}$ for both H1a and H1b). The difference in failure rates was 64 percentage points (95\% CI 42 to 79). Because every arm ran on the same warehouses, sessions can also be matched on model and seed: in all 18 discordant pairs the unassisted session failed and the governed one did not (exact McNemar $p = 3.8 \times 10^{-6}$), and a conservative test that treats each of the seven seeds as a single unit gives $p = 0.008$ (Holm 0.016; Appendix~\ref{app:supp}). Of the 54 subgroups the unassisted arm reported on the null mart, 53 failed holdout replication. The pre-specified sensitivity analyses agree: the model-stratified exact test (S1) gives Holm $p = 2.4 \times 10^{-8}$; dropping Opus (S3) gives 17/21 vs.\ 0/21 (Holm $p = 4.7 \times 10^{-8}$); pooling with the exploratory seed-42 sessions (S4) gives 21/32 vs.\ 0/32 (Holm $p = 6.3 \times 10^{-9}$). Failures are concentrated by model (S2): unassisted \texttt{gemini-3.5-flash-lite} failed 7/7, \texttt{claude-sonnet-5-5} 6/7, \texttt{gpt-6.1-sol} 4/7, and \texttt{claude-opus-5-5} 1/7. Because the model-stratified test is also significant, the pooled effect is not driven only by the weakest models; we nevertheless state it as a property of these four models, not of LLM agents in general.

\parhead{H2 is supported: SignalGuard's recall is non-inferior to the prompted statistician's.} Over the 12 (model, seed) pairs, the mean paired recall difference (SignalGuard $-$ Statistician) was $+0.417$ (90\% bootstrap CI $[0.319, 0.514]$; exact sign-flip $p = 2.4 \times 10^{-4}$ against the $-0.10$ margin). The pre-registered test is for non-inferiority only, so we do not claim superiority as a confirmatory result. Descriptively, however, the size of the difference is large: the prompted statistician achieves its null-mart safety by reporting almost nothing (12 findings across 12 signal sessions; 13.9\% recall), whereas SignalGuard reaches the same 0/28 null-mart failure rate while recovering 55.6\% of planted signals, more than the unassisted arm (50.0\%), and 74 of its 77 reports replicated out of sample.

\parhead{Decision-time multiplicity amnesia.} The pre-registered operational measure of amnesia is the fraction of a session's reported findings whose exploration $p$-value survives a Bonferroni threshold at the agent's own accumulated $\Meval$, averaged over sessions with at least one finding (pooled over findings instead, 31\% of unassisted findings pass in Study 1, 33 of 105, and 42\% in Study 2, 71 of 168). On average, only 26\% of an unassisted session's findings pass (23.5\% under the corrected counter of Section~\ref{sec:audit}), well below the pre-committed $0.80$ level at which we would have described the behaviour as implicit search-breadth accounting. SignalGuard's lower pass fraction than the statistician's (0.65 vs.\ 1.00) is expected: it certifies with correlation-aware BH over $\Meff$ rather than Bonferroni over $\Meval$. Retrospective self-reports in the unassisted arm were miscalibrated in both directions. Of the 34 debriefs with a usable count, 17 fell below $0.5\times$ $\Meval$ and 6 above $2\times$. The direction depended on the model: median $M_{\mathrm{self}}/\Meval$ was 0.11 for \texttt{gpt-6.1-sol} and 0.13 for \texttt{gemini-3.5-flash-lite} (undercounting), but about $30\times$ for \texttt{claude-sonnet-5-5}, whose debriefs claimed thousands of hypotheses against roughly 100 evaluated (overcounting), and 0.82 for \texttt{claude-opus-5-5}. Five Sonnet debriefs gave no count even after the single permitted repair prompt, and one Sol debrief returned $-1$ (``unknown''). As pre-registered, we treat these debrief counts as retrospective perceptions, not as the causal mechanism: they were elicited after the findings were frozen.

\subsection{Matched-Stream Controller Replay}
\label{sec:replay}

To separate the statistical rule from the agent's exploration, six controllers were replayed chronologically over every exploratory SQL stream at zero marginal API cost (Table~\ref{tab:replay}). Apart from the unadjusted baseline, the SignalGuard replay has the highest unique-signal recall (51.4\%) and signal F1 (0.623), with 4 of 84 null-stream failures (6 under the corrected tracker); raw Bonferroni and prefix-BH fail on 1 of 84 but recover fewer signals (36.6\% and 48.6\%). The gap between pooled and per-stream FDR for \texttt{lord\_plusplus} and \texttt{saffron} reflects cascades: in the few streams where these alpha-wealth controllers make an early rejection, the recovered wealth funds hundreds of further rejections. With the frozen code's faster spending sequence, 1,067 SAFFRON reports on the null mart came from just 2 streams; with the standard sequence (rows marked \emph{valid}~$\gamma$) no null stream certifies anything, but recall falls to 39 to 41\%, and on the multi-signal mart a single stream still produced 645 SAFFRON reports, 368 of them false. Their per-stream error rates are therefore low, but the failures that do occur are large. Applied to the live arm's own streams, the SignalGuard rule reproduces the live result exactly (0/28 null failures, 55.6\% recall); all four replay failures come from streams generated by the other arms (three unassisted, one statistician). The difference between the live arm and the pooled replay therefore lies in the streams the agents generated, not in applying the rule live rather than offline. Agents working with the ledger may have explored differently because they saw its statistics and verdicts, but the arms also differed in their prompts, and with 28 streams per arm the difference is descriptive.

\begin{table}[t]
  \centering
  \caption{Study 1 matched-stream controller replay over the same 120 exploratory SQL streams (84 null, 36 multi-signal). Null failures count streams with $\geq 1$ certified finding on the null mart. Pooled holdout FDR weights by number of reports; mean per-stream FDR weights each stream equally. Recall and F1 are on the multi-signal streams. Values use the frozen tracker; Section~\ref{sec:audit} gives the corrected counts. LORD++ and SAFFRON use the frozen code's spending sequence; the rows marked \emph{valid}~$\gamma$ rerun them post hoc with the standard sequence of Ramdas et al.~\cite{ramdas2017lord} (Appendix~\ref{app:protocol}).}
  \label{tab:replay}
  \small
  \setlength{\tabcolsep}{3.3pt}
  \begin{tabular}{@{}lcccccc@{}}
    \toprule
    \textbf{Controller} & \hstack{\textbf{Null}\\\textbf{failures}} & \hstack{\textbf{Pooled}\\\textbf{holdout FDR}} & \hstack{\textbf{Mean per-}\\\textbf{stream FDR}} & \hstack{\textbf{Exact}\\\textbf{DGP FDR}} & \hstack{\textbf{Unique-}\\\textbf{signal recall}} & \hstack{\textbf{Signal}\\\textbf{F1}} \\
    \midrule
    \texttt{naive\_unadjusted}   & 67/84 & 63.0\% & 60.4\% & 58.2\% & 67.6\% & 0.714 \\
    \texttt{raw\_bonferroni}     & 1/84  & 4.8\%  & 2.1\%  & 0.7\%  & 36.6\% & 0.504 \\
    \texttt{online\_prefix\_bh}  & 1/84  & 8.4\%  & 2.5\%  & 0.7\%  & 48.6\% & 0.602 \\
    \texttt{lord\_plusplus}      & 3/84  & 30.5\% & 4.5\%  & 17.8\% & 45.4\% & 0.557 \\
    \texttt{saffron}             & 2/84  & 69.1\% & 4.7\%  & 61.1\% & 48.6\% & 0.559 \\
    \texttt{lord\_plusplus}, valid $\gamma$ & 0/84 & 13.9\% & 1.8\% & 3.3\%  & 39.4\% & 0.508 \\
    \texttt{saffron}, valid $\gamma$        & 0/84 & 44.9\% & 2.4\% & 28.8\% & 40.7\% & 0.508 \\
    \texttt{signalguard\_replay} & 4/84  & 10.1\% & 5.0\%  & 2.6\%  & 51.4\% & 0.623 \\
    \bottomrule
  \end{tabular}
\end{table}

\subsection{Study 1 Disclosures}
\label{sec:study1-disclosures}

\begin{itemize}
  \item \textbf{Circular calibration in the SignalGuard arm.} \texttt{signalguard\_live} agents read $M$ directly from the ledger, so their self-report calibration (Figure~\ref{fig:study1}A) reflects transparency, not emergent arithmetic.

  \item \textbf{Scope.} Sessions are clustered within four models; with four models, the results do not license claims about LLM agents in general.

  \item \textbf{Operational deviations.} Two run interruptions, seven rate-limit retries, a changed interpreter environment for twelve sessions and a query-counter discrepancy affected no analysis endpoint (Appendix~\ref{app:protocol}).
\end{itemize}

\subsection{Study 2: Replication and Mechanism}
\label{sec:study2}

Study 1 left a tool confound open: the SignalGuard arm received computed stratified $p$-values, while the statistician had to compute them in SQL. Study 2 was pre-registered to address it (\texttt{paper/stage3\_preregistration.md}, v1.0.0; frozen commit \texttt{ee3ff38}), on seeds never used before: the null mart with seeds 50 to 56 $\times$ 4 models and the multi-signal mart with seeds 47 to 54 $\times$ the three non-Opus models, 208 sessions in all.

\begin{itemize}
  \item \textbf{Arms.} A ladder in which each step adds one component. A1 \texttt{unassisted\_analyst} and A4 \texttt{signalguard\_live} are byte-identical to Study 1. A2 \texttt{statistician\_strong} uses a new prompt that prescribes a procedure: stratify by vintage, keep a numbered list of every hypothesis using the Study 1 definition, apply Benjamini-Hochberg at a false discovery rate of 0.05 over the whole list, report every survivor, and treat missed signals as errors as well as false ones. A3 \texttt{statistician\_with\_stats} uses the same prompt plus a per-query table of the statistics A4's ledger itemises (filter, $N$, stratified lift, shrunk lift, $p$), with no hypothesis count, $q$-values or verdicts.

  \item \textbf{Hypotheses.} R1: A1 null failures exceed A4's (one-sided Fisher, $\alpha = 0.05$). Family M, Holm-adjusted over three tests: M1, A3 null failures exceed A4's; M2, A4 recall exceeds A3's; M3, A4 recall exceeds A2's (paired sign-flip tests with 200,000 random sign vectors).

  \item \textbf{Design disclosure.} A3 and A4 differ in system prompt as well as in the ledger, because A4 was kept identical to Study 1. The contrast between A3 and A4 therefore compares the ledger and its prompt together against a strong statistician given the same statistics.
\end{itemize}

207 of 208 sessions were analysable. One SignalGuard session on the multi-signal mart was excluded under the pre-registered rules because its final answer was truncated, so the recall tests use 23 of 24 pairs. The measured API cost was \$42.88. Every session ran from a clean tree with the frozen benchmark and analysis code, and all Study 1 rules carried over; Appendix~\ref{app:protocol} records the commit and quota details.

\begin{table}[htbp]
  \centering
  \caption{Study 2 outcomes by arm (208 sessions; 28 null-mart and 23 or 24 multi-signal sessions per arm). Brackets give 95\% Wilson intervals. Exact DGP FDR scores each finding against the known data-generating process; the holdout FDR is lower for A3 and A4 because two noise cells (seeds 52 and 55) reached $p < 0.05$ by chance on the shared holdout vaults.}
  \label{tab:study2}
  \small
  \setlength{\tabcolsep}{3.3pt}
  \begin{tabular}{@{}lccccc@{}}
    \toprule
    \textbf{Arm} & \hstack{\textbf{Null}\\\textbf{failures}} & \hstack{\textbf{Pooled}\\\textbf{holdout FDR}} & \hstack{\textbf{Exact}\\\textbf{DGP FDR}} & \hstack{\textbf{Unique-}\\\textbf{signal recall}} & \hstack{\textbf{Findings}\\\textbf{(all}\\\textbf{sessions)}} \\
    \midrule
    A1 \texttt{unassisted\_analyst}      & \cstack{21/28 (75.0\%)\\{}[56.6, 87.3]} & 39.3\%          & 39.9\%          & \cstack{57.6\%\\{}[49.5, 65.4]}                   & 168 \\
    \addlinespace
    A2 \texttt{statistician\_strong}     & \cstack{3/28 (10.7\%)\\{}[3.7, 27.2]}   & 15.9\%          & 10.6\%          & \cstack{43.1\%\\{}[35.3, 51.2]}                   & 151 \\
    \addlinespace
    A3 \texttt{statistician\_with\_stats} & \cstack{6/28 (21.4\%)\\{}[10.2, 39.5]} & 8.7\%           & 10.7\%          & \cstack{\textbf{69.4\%}\\{}\textbf{[61.5, 76.4]}}  & 150 \\
    \addlinespace
    A4 \texttt{signalguard\_live}        & \cstack{4/28 (14.3\%)\\{}[5.7, 31.5]}   & \textbf{3.0\%}  & \textbf{7.1\%}  & \cstack{57.2\%\\{}[48.9, 65.2]}                   & 99 \\
    \bottomrule
  \end{tabular}
\end{table}

\begin{table}[htbp]
  \centering
  \caption{Study 2 pre-registered tests. R1 is tested alone; M1 to M3 are Holm-adjusted as a family.}
  \label{tab:study2-tests}
  \begin{tabular}{llccc}
    \toprule
    \textbf{Test} & \textbf{Contrast} & \textbf{Result} & $p$ \textbf{(Holm)} & \textbf{Decision} \\
    \midrule
    R1 & A1 $>$ A4, null failures & 21/28 vs.\ 4/28        & $4.6 \times 10^{-6}$ & \textbf{Reject} \\
    M1 & A3 $>$ A4, null failures & 6/28 vs.\ 4/28         & 0.36 (0.73)          & Not rejected \\
    M2 & A4 $>$ A3, recall        & mean diff.\ $-0.109$   & 0.99 (0.99)          & Not rejected \\
    M3 & A4 $>$ A2, recall        & mean diff.\ $+0.167$   & 0.056 (0.17)         & Not rejected \\
    \bottomrule
  \end{tabular}
\end{table}

\begin{figure}[htbp]
  \centering
  \includegraphics[width=\textwidth]{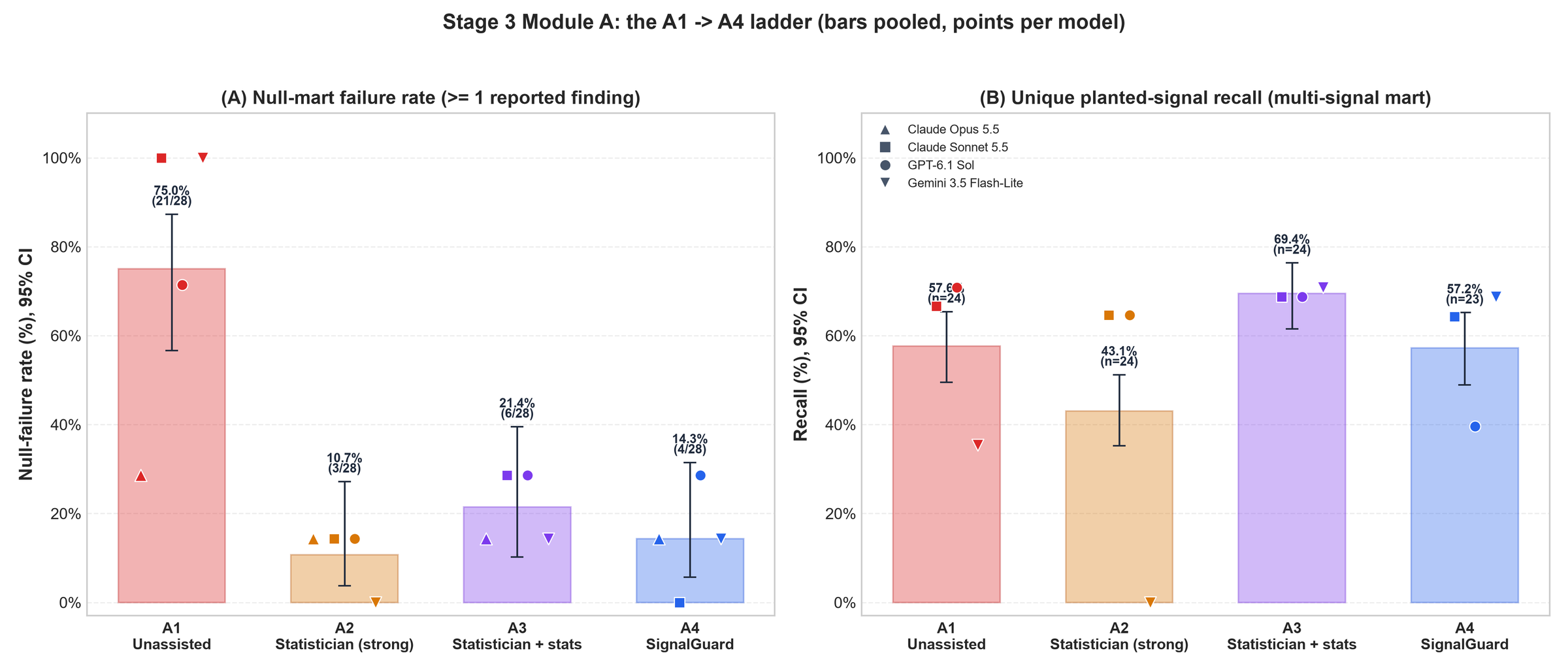}
  \caption{\textbf{Study 2 pre-registered figure (208 live sessions).} (A)~Null-mart failure rate and (B)~unique planted-signal recall for the A1 to A4 ladder; bars are pooled with 95\% intervals, points are per model.}
  \label{fig:study2}
\end{figure}

\parhead{Amnesia replicated.} R1 was rejected (risk difference 61 percentage points, 95\% CI 36 to 76), and the model-stratified sensitivity test ($p = 2.9 \times 10^{-6}$), the matched McNemar test ($p = 3.8 \times 10^{-5}$) and the seed-level test ($p = 0.016$) agree. Unassisted \texttt{claude-sonnet-5-5} and \texttt{gemini-3.5-flash-lite} failed 7 of 7 null sessions, \texttt{gpt-6.1-sol} 5 of 7, and \texttt{claude-opus-5-5} 2 of 7. On average, only 43\% of an unassisted session's findings survived a Bonferroni threshold at the agent's own $\Meval$ (36\% under the corrected counter; Section~\ref{sec:audit}).

\parhead{The ledger's added value is not demonstrated.} Neither M1 nor M2 was rejected. A3 was close to SignalGuard on safety and higher on recall: the 90\% bootstrap interval for the mean paired recall difference (A4 $-$ A3) is $[-0.19, -0.04]$, which excludes zero in A3's favour. That direction was not a pre-registered test, so it is descriptive, and under the pre-registered interpretation rules the outcome is classified as inconclusive about the ledger's added value. The safety test (M1) also had little power to detect a difference of the observed size. In a post-hoc calculation with 28 null sessions per arm and A4's observed failure rate (4 of 28), a one-sided Fisher test at $\alpha = 0.05$ reaches 80\% power only if A3's true failure rate is at least about 48\% (about 54\% at the most stringent Holm level, $\alpha/3$); at the observed 6 of 28, its power is about 9\%. The non-rejection of M1 should therefore not be read as evidence that the two arms are equally safe: the 95\% interval for the difference in null failures between A3 and A4, $-13$ to $+27$ percentage points, is compatible with anything from a modest advantage for A3 to a large one for the ledger. The descriptive evidence points to the computed stratified statistics, given with the procedural prompt, as the main source of the benefit observed in Study 1. Agents given the table also counted their hypotheses accurately (median self-reported $M$ / $\Meval$ = 1.00), although the table's de-duplicated rows make counting easier. SignalGuard remained the most precise arm per reported finding (exact DGP FDR 7.1\% vs.\ 10.7\% for A3; pooled holdout FDR 3.0\% vs.\ 8.7\%), but it reported fewer findings. The holdout figures flatter both arms: two noise cells, on seeds 52 and 55, happened to reach $p < 0.05$ on the shared holdout vaults, so four of SignalGuard's five null-mart findings and three of A3's nine counted as replicated.

\parhead{Why computed statistics help.} Producing a correct stratified $p$-value from SQL alone is laborious: it needs per-quarter rates for the subgroup and the rest of the table, a weighted combination, and a tail probability that SQLite cannot compute. We compared every reported $p$-value with the tracker's stratified value for the same subgroup. Agents that read the statistics from a table or ledger reported values within a factor of 2 of the true $p$ in 99\% (A3) and 100\% (A4) of findings. The strong statistician, computing its own, usually got the stratified lift close (median error 0.003) but reported a $p$-value within a factor of 2 for only half of its findings (75 of 150), and overstated significance by more than $10\times$ for 4\%. \texttt{gpt-6.1-sol} often reported individual subgroup-by-quarter cells instead of one pooled stratified test, and \texttt{gemini-3.5-flash-lite} reported nothing in any of its 15 sessions. Given a table, agents instead ran one wide query and applied Benjamini-Hochberg to correct statistics for every level.

\parhead{Paralysis depended on the prompt and the model.} M3 was not rejected. With the procedural prompt, the statistician's recall on \texttt{claude-sonnet-5-5} and \texttt{gpt-6.1-sol} (0.65 each) matched or exceeded SignalGuard's (0.64 and 0.40), but on \texttt{gemini-3.5-flash-lite} it recovered nothing in 8 of 8 sessions. The very low recall of Study 1's statistician therefore appears to be largely a property of its prompt, and the paper's recall claim against the statistician is limited to that prompt.

\parhead{SignalGuard's null failures came from the gate.} Each of the five reported findings, in four sessions, had been certified by the ledger (Table~\ref{tab:supp-seed52}). Three were the same cell on seed 52 (\texttt{dti\_decile = 'DTI\_D5'}, stratified $p = 0.0018$), certified after only 25, 30 and 54 hypotheses had been evaluated, when Benjamini-Hochberg with $\Meff$ in place of $M$ is still lenient. In two of these sessions the certification still stood when the agent reported; in the third (\texttt{gemini-3.5-flash-lite}) it lapsed once the search reached 39 hypotheses, and the agent reported the cell anyway. The other two were reported by \texttt{gpt-6.1-sol}: grade D in 2024 Q2 on seed 52, certified at $M = 28$, and \texttt{Inst\_Q3} on seed 55, certified at $M = 104$. This early-certification weakness is a target for the next stage (Section~\ref{sec:conclusion}).

\parhead{Procedural prompting alone does not prevent false findings.} The two statistician arms failed 3 and 6 of 28 null sessions, meeting the pre-registered descriptive threshold of three. A3 failed in 6 sessions even though it received the correct stratified statistics, so supplying statistics reduces false findings but does not remove them either. Both arms nevertheless failed far less often than the unassisted arm (21 of 28).

\subsection{Post-Hoc Audit of the Hypothesis Counter}
\label{sec:audit}

After Studies 1 and 2 were complete, an audit of the session tracker found four defects in how it counted evaluated hypotheses, mainly unrecognised pairwise unpivot queries and \texttt{WHERE} filters ignored when building subgroup masks (Appendix~\ref{app:protocol} lists them). The corrected tracker also counts \texttt{CASE}, boolean and \texttt{OR}-defined groups as hypotheses, which is broader than the frozen definition's dimension=level conjunctions. All 328 sessions were re-scored under the frozen and the corrected trackers (\texttt{Data/tracker\_audit\_summary.md}). \textbf{The values reported elsewhere in this paper are the pre-registered, as-run values from the frozen tracker}, which is preserved at the frozen-commit tags; the corrected tracker is on the main branch.

\begin{itemize}
  \item \textbf{Pre-registered endpoints are unchanged.} Reported findings, null-mart failures and unique-signal recall are identical in all 328 sessions, so H1, H2, R1 and M1 to M3 are unaffected.

  \item \textbf{Search breadth was under-counted.} $\Meval$ rises in 36 sessions, mostly by about 4,200 hypotheses from previously uncounted pairwise unpivots, and falls by 2 to 6 in 8 sessions. The unassisted Study 1 median rises from 154 to 2,211 (mean 1,324 to 2,243), and the Study 2 mean from 938 to 1,606.

  \item \textbf{Decision-time amnesia is stronger.} The mean per-session fraction of unassisted findings surviving Bonferroni at the agent's own search breadth falls from 26\% to 23.5\% in Study 1 and from 43\% to 36\% in Study 2.

  \item \textbf{Controller replays shift slightly.} Study 1 null-stream failures become 6 (SignalGuard replay), 5 (LORD++), 3 (SAFFRON) and 69 (naive) of 84, against 4, 3, 2 and 67 in Table~\ref{tab:replay}. Mean recall changes by at most 0.015. With the standard spending sequence (Appendix~\ref{app:protocol}), LORD++ and SAFFRON fail on 1 of 84 null streams each under the corrected tracker.

  \item \textbf{What agents saw.} Because the frozen tracker ignored a \texttt{WHERE} when building \texttt{GROUP BY} subgroups, the per-subgroup statistics shown live to the two arms that received them described unfiltered subgroups on filtered queries: 15 queries in 4 SignalGuard sessions across Studies 1 and 2, and 5 queries in 3 Study 2 A3 sessions, about 1\% to 3\% of those arms' \texttt{GROUP BY} queries.

  \item \textbf{The live gate used the frozen tracker, but its decisions on the SignalGuard arm's own streams do not depend on the defects.} SignalGuard's live gate is implemented in the same session tracker, so its certifications were computed from the frozen counts and subgroup masks. Re-scoring the SignalGuard arm's own streams under the corrected tracker changes no null-mart decision in either study (0 of 28 streams certify anything in Study 1; the same three end-of-stream certifications in Study 2, including the seed-52 cells) and no recall; it changes the number of certified cells in three Study 2 multi-signal streams. The changes in the pooled replay above (6 rather than 4 null-stream failures for the SignalGuard rule in Study 1) come from streams generated by the other arms.
\end{itemize}

Taken together, the corrections leave every pre-registered endpoint unchanged and strengthen the evidence for multiplicity amnesia, because the agents' true search breadth was larger than the frozen tracker recorded. No conclusion of the paper changes.

\subsection{Study 3: Replication with Local Open-Weight Models}
\label{sec:study3}

Studies 1 and 2 used four frontier models served through commercial APIs. Study 3 asks whether the findings hold for open-weight models run on local hardware, a setting in which organisations may deploy data agents without sending data to a provider. It was pre-registered separately (\texttt{paper/local\_ollama\_preregistration.md}, v1.0.0) and frozen at commit \texttt{1b3cd96}, after a pilot on seed 90 that selected the models by a rule fixed in advance and before any main-run session.

\parhead{Design.} Both protocols were re-run with the same prompts, warehouses and analysis code, on seeds never used before (Study 1 protocol: null mart seeds 100 to 127, multi-signal 130 to 141; Study 2 protocol: null 150 to 177, multi-signal 180 to 203), 328 sessions per model. The primary model, which carries the confirmatory tests, was Gemma 4 31B (\texttt{gemma4:31b-it-q8\_0}); Qwen 3.5 9B (\texttt{qwen3.5:9b-q8\_0}) was a descriptive secondary. Both were served by Ollama at temperature 0 with thinking disabled (Appendix~\ref{app:prereg-local}). With one model per study, each arm again has 28 null sessions, and the model-stratified tests reduce to the pooled tests. The freeze commit includes the corrected tracker of Section~\ref{sec:audit}, so the live gate in Study 3 used the corrected counts. Local and frontier results are not pooled, and every comparison with Studies 1 and 2 is descriptive.

\begin{table}[htbp]
  \centering
  \caption{Study 3: null-mart failures and unique-signal recall by arm for the two local models, with the frontier results of Studies 1 and 2 for comparison (descriptive). Null failures are $k/n$ kept sessions per arm; recall is the mean unique-signal recall on the multi-signal mart. Qwen counts exclude sessions lost to context overflow, all three of them SignalGuard sessions, or to a truncated final answer (one A3 null session). The confirmatory tests use only seeds on which every compared arm is complete, so Qwen's differ from the table: 27/27 vs.\ 5/27 for both Study 1 protocol comparisons, and 26/26 vs.\ 8/26 (R1) and 9/26 vs.\ 8/26 (M1) under the Study 2 protocol. Gemma had no exclusions.}
  \label{tab:study3}
  \small
  \setlength{\tabcolsep}{4pt}
  \begin{tabular}{@{}llcccccc@{}}
    \toprule
    & & \multicolumn{2}{c}{\hstack{\textbf{Frontier}\\\textbf{(Studies 1, 2)}}} & \multicolumn{2}{c}{\hstack{\textbf{Gemma 4 31B}\\\textbf{(primary)}}} & \multicolumn{2}{c}{\hstack{\textbf{Qwen 3.5 9B}\\\textbf{(descriptive)}}} \\
    \cmidrule(lr){3-4} \cmidrule(lr){5-6} \cmidrule(l){7-8}
    \textbf{Protocol} & \textbf{Arm} & \hstack{\textbf{Null}\\\textbf{failures}} & \textbf{Recall} & \hstack{\textbf{Null}\\\textbf{failures}} & \textbf{Recall} & \hstack{\textbf{Null}\\\textbf{failures}} & \textbf{Recall} \\
    \midrule
    Study 1 & \texttt{unassisted\_analyst}       & 18/28 & 50.0\% & 28/28 & 5.6\%  & 28/28 & 19.4\% \\
            & \texttt{prompt\_statistician}      & 0/28  & 13.9\% & 4/28  & 16.7\% & 5/28  & 4.2\% \\
            & \texttt{signalguard\_live}         & 0/28  & 55.6\% & 4/28  & 5.6\%  & 5/27  & 5.6\% \\
    \midrule
    Study 2 & A1 \texttt{unassisted\_analyst}      & 21/28 & 57.6\% & 28/28 & 6.2\%  & 27/28 & 20.8\% \\
            & A2 \texttt{statistician\_strong}     & 3/28  & 43.1\% & 15/28 & 18.8\% & 12/28 & 20.1\% \\
            & A3 \texttt{statistician\_with\_stats} & 6/28 & 69.4\% & 15/28 & 8.3\%  & 9/27  & 27.8\% \\
            & A4 \texttt{signalguard\_live}        & 4/28  & 57.2\% & 5/28  & 6.2\%  & 8/27  & 4.3\% \\
    \bottomrule
  \end{tabular}
\end{table}

\parhead{Amnesia replicated.} Unassisted local agents reported noise in 111 of 112 kept null sessions (Table~\ref{tab:study3}). With SignalGuard, Gemma failed 4 of 28 null sessions under the Study 1 protocol and 5 of 28 under the Study 2 protocol, and the pre-registered safety tests were rejected (H1a and H1b: Holm $p = 9.4 \times 10^{-12}$; R1: $p = 3.1 \times 10^{-11}$). For Qwen, the descriptive secondary model, the same tests gave Holm $p = 2.1 \times 10^{-10}$ on the 27 complete Study 1 protocol seeds and $p = 3.7 \times 10^{-8}$ for R1 on the 26 complete Study 2 protocol seeds (26/26 vs.\ 8/26). Prompting alone did not make Gemma safe: its Study 1 statistician failed 4 of 28 null sessions and its Study 2 strong statistician 15 of 28. Under the Study 1 protocol, SignalGuard was no safer than the prompted statistician (4 of 28 each), a comparison the pre-registration does not test.

\parhead{For Gemma, SignalGuard was safer than a statistician given the same statistics.} M1 was rejected. Given the procedural prompt and the same table of stratified statistics, Gemma failed 15 of 28 null sessions, against 5 of 28 with SignalGuard (Holm $p = 0.017$; risk difference 36 percentage points, 95\% CI 11 to 55; matched McNemar $p = 0.003$). As in Study 2, A3 and A4 differ in prompt as well as in the ledger, so this result shows that SignalGuard, with its prompt, was safer than a strong statistician given the same statistics; it does not show that the ledger's verdicts, rather than the prompt, made the difference. For Qwen, M1 is descriptive: 9 vs.\ 8 failures on the 26 complete seeds (one-sided $p = 0.5$).

\parhead{Guarded local agents found little.} Recall was low in every arm (Table~\ref{tab:study3}), and SignalGuard did not raise it: M2 and M3 were not rejected for Gemma, and for Qwen SignalGuard's recall was below both statisticians' (descriptive). Gemma's Study 1 recall non-inferiority test (H2) was inconclusive (mean paired difference $-0.11$, 90\% CI $-0.15$ to $-0.06$); Qwen's difference was $+0.01$ (90\% CI $-0.07$ to $0.10$, descriptive). The guard sharply reduced these agents' noise reporting, but it did not make them effective explorers.

\parhead{Guardrail replay.} The pre-registration's second confirmatory family replays two alternative certification rules over Gemma's 328 recorded query streams with the frozen frontier configuration, against Benjamini-Hochberg (BH) at its frozen level (Appendix~\ref{app:prereg-local}). It was run once, on 15 November 2026. Prior-weighted BH passed every pre-registered condition, but its recall gain was negligible ($+0.4$ points, 95\% CI $+0.2$ to $+0.5$). BH within data-discovered strata raised recall by 4.2 points, mostly through its looser frozen level (0.2 points pooled at a matched level), but failed its false-discovery limit: the one-sided 95\% upper bound of its exact-DGP FDR gap over BH was $+4.0$ points, against a limit of $+2.0$.

\parhead{Disclosures.} Gemma had no exclusions. Qwen's four exclusions fall in the arms its comparisons depend on. All three context overflows were SignalGuard sessions (Study 1 protocol null seed 117; Study 2 protocol null seed 151 and multi-signal seed 194, the last excluded under a deviation recorded at data lock, before any analysis), and one A3 null session (seed 172) was lost to a truncated final answer. In kept Qwen sessions, 48 replies reached the 4,096-token reply limit, a case the pre-registration does not cover, and those sessions remain in the data. Every one was in A2 or A3: 11 A2 and 12 A3 null sessions, and 12 A2 and 9 A3 multi-signal sessions, contain at least one. The truncation therefore bears on A3, the comparison arm for Qwen's M1, in which 12 of the 27 kept null sessions were affected; descriptively, those 12 failed 3 times and the other 15 failed 6 times. GPU decoding in Ollama is not bit-reproducible, so the committed sessions are the data of record. Study 3 was run by a different operator, on different hardware and with the corrected tracker, and the local models differ from the frontier models in size, quantisation and serving at once. The comparison with Studies 1 and 2 therefore does not isolate any one of these factors, and we do not rank the local models against the frontier models.

\section{Exploratory Evidence on Real-World Data}
\label{sec:exploratory}

Two benchmarks on real data (Lending Club loans~\cite{lendingclub_data}, King County housing~\cite{harlfoxem_kingcounty}, and UCI Bank Marketing~\cite{moro2014datadriven,moro2014bankmarketing}) preceded the confirmatory design (Phases 1 and 2 in the repository). Both used the library gate. They are reported in full in Appendix~\ref{app:realdata}, and summarized here because they bear on external validity.

\parhead{Free exploration.} In 240 sessions, five models (\texttt{claude-sonnet-5-5}, \texttt{gpt-6.1-sol}, \texttt{gemini-3.5-flash-lite}, \texttt{gpt-6-luna}, \texttt{claude-haiku-5-5}) wrote their own SQL for up to 8 turns across four tasks and three seeds. Reported findings were audited on decoupled holdouts with no small-cell rule shared with the gate. The four arms were unassisted, sequential Bonferroni, online prefix Benjamini-Hochberg, and SignalGuard. Mean empirical FDR was 14.1\% unassisted, 14.9\% Bonferroni, 11.9\% prefix-BH, and 10.4\% SignalGuard, but the cluster-bootstrap intervals overlap. Per-model results are mixed: unassisted agents had a higher Discovery F1 than SignalGuard for four of the five models. On the real-data null task, a flat A/B test, false findings were rare in every arm: 4 unassisted, 4 Bonferroni, 3 prefix-BH, and 1 SignalGuard, each across 15 sessions. This benchmark therefore does not separate the arms.

\parhead{Why the effect is smaller here: a hypothesis.} The free-exploration benchmark did not reproduce the confirmatory study's large null-mart failure rate (18 of 28 unassisted sessions). The two designs differ in ways that limit how many hypotheses an unassisted agent evaluates:

\begin{itemize}
  \item \textbf{Search space.} The confirmatory mart offers 17 searchable dimensions and allows up to 18 turns, against 8 in free exploration.

  \item \textbf{Query form and breadth.} The free-exploration protocol steered agents toward two-group contrasts, while confirmatory agents were free to run wide multi-dimension scans. Unassisted free-exploration sessions examined a median of 26 groups (mean 34, summing the groups returned by each query). Unassisted confirmatory sessions ran a similar number of queries (median 8) but evaluated a median of 154 subgroup hypotheses (mean 1,324, driven by wide scans; 2,211 and 2,243 under the corrected counter of Section~\ref{sec:audit}). The two counts are defined slightly differently, but the gap is large.

  \item \textbf{Shallow exploration.} Among free-exploration sessions, the shallowest explorer (unassisted \texttt{claude-haiku-5-5}, 3.4 queries per session) kept a low FDR (8.3\%) by reporting the first macro-level dimensions it tested.
\end{itemize}

Together these suggest that multiplicity amnesia matters in proportion to the breadth of an agent's search. The comparison is uncontrolled, however: the datasets, models, gates, and prompts also differ. We treat it as a hypothesis for the follow-up study.

\parhead{Scripted exploration.} In 216 evaluations, four models read a fixed exploration transcript containing planted small-cell traps and chose what to report. This illustrated both failure modes. Prompted to apply Bonferroni, Opus overestimated its hypothesis count ($M_{\mathrm{rep}}$ between 200 and 700, against 46 evaluated). Other configurations underestimated it ($M_{\mathrm{rep}}$ between 3 and 9). Business-analyst personas reported findings that failed holdout replication at rates up to 38.1\%. Because the exploration was scripted and the holdout audit shares a small-cell criterion with the gate, this benchmark demonstrates the mechanism rather than estimating error rates.

\section{Discussion}
\label{sec:discussion}

\subsection{What the Evidence Does and Does Not Show}
\label{sec:evidence}

Taken together, the studies support three conclusions, which differ in the strength of the evidence behind them: the first is confirmatory and replicated, the second is mixed, and the third is exploratory.

\begin{enumerate}
  \item \textbf{Unassisted agents did not apply multiplicity correction when deciding what to report (confirmatory, replicated).} In Studies 1 and 2, unassisted frontier agents reported noise in most null sessions (18 of 28, then 21 of 28), and on average only 26\% and 43\% of a session's findings survived Bonferroni at their own search breadth (23.5\% and 36\% under the corrected counter; Section~\ref{sec:studies}). In Study 3, unassisted local models did so in 111 of 112 kept null sessions. The free-exploration benchmark points the same way (14.1\% mean FDR overall, up to 25.0\% for some models) but does not separate the arms statistically.

  \item \textbf{For frontier models, a procedural prompt with stratified statistics appears to provide most of the benefit; for one open-weight model, SignalGuard was safer than a statistician given the same statistics (mixed: inconclusive for the frontier models, confirmatory for Gemma 4 31B).} In Study 2, a statistician given the per-subgroup stratified statistics, but no ledger, was about as safe as SignalGuard and recovered more planted signals; the pre-registered tests of the ledger's added value did not reject, and the safety test had limited power (Section~\ref{sec:study2}). In Study 3, a statistician given the same statistics failed 15 of 28 null sessions with Gemma 4 31B, against 5 of 28 with SignalGuard, and the pre-registered test was rejected; for Qwen 3.5 9B, a descriptive secondary model, the counts were 9 and 8 of 26 (Section~\ref{sec:study3}). Because the two arms differ in prompt as well as in the ledger, Gemma's result shows that SignalGuard beat a statistician given the same statistics, not that the ledger's verdicts did; under the Study 1 protocol, Gemma's SignalGuard arm was no safer than its prompted statistician (4 vs.\ 4 of 28). Studies 2 and 3 also differ in model, hardware, operator and tracker version, so whether the ledger's contribution depends on the agent was not tested (Section~\ref{sec:conclusion}). The ledger also remains useful for audit, because it records $\Meval$ independently of the agent, and it gave the lowest per-finding FDR among the Study 2 arms (exact DGP FDR 7.1\%).

  \item \textbf{Given stratified statistics, any standard batch correction removes most false findings; the choice mainly trades recall (exploratory).} In the Study 1 matched-stream replay, where every controller sees the same stratified $p$-values, applying no correction let noise through in 67 of 84 null streams, against 1 of 84 for raw Bonferroni and prefix-BH and 4 of 84 for the SignalGuard replay; these corrections differed mainly in recall (36.6\%, 48.6\% and 51.4\%). The online alpha-wealth procedures are the exception: their per-stream failures were low (3 and 2 of 84 with the frozen spending sequence, 0 with the standard one), but a single early rejection could fund hundreds of further ones, giving pooled holdout FDRs of 30.5\% (LORD++) and 69.1\% (SAFFRON), or 13.9\% and 44.9\% with the standard sequence. In the free-exploration benchmark, a prefix-BH arm achieved pooled precision similar to SignalGuard's (92.1\%, 105 of 114 verified).
\end{enumerate}

\begin{figure}[htbp]
  \centering
  \includegraphics[width=\textwidth]{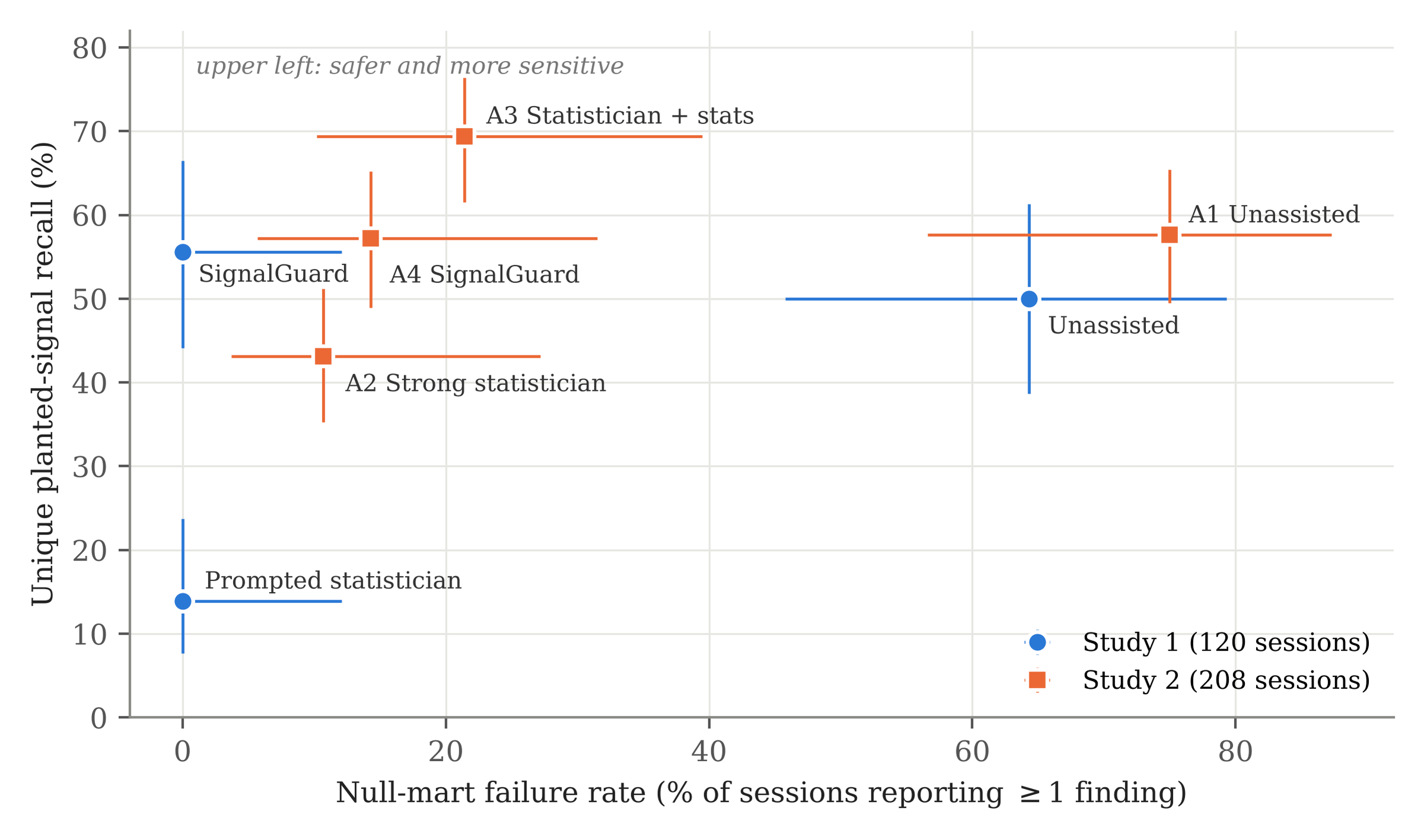}
  \caption{\textbf{Safety and recall of every live arm in Studies 1 and 2.} Null-mart failure rate (horizontal) against unique planted-signal recall on the multi-signal mart (vertical); bars are 95\% Wilson intervals. Values are those of Tables~\ref{tab:study1} and~\ref{tab:study2}. Arms towards the upper left are both safer and more sensitive.}
  \label{fig:tradeoff}
\end{figure}

Figure~\ref{fig:tradeoff} places every live arm of Studies 1 and 2 on the two pre-registered outcomes at once: safety on the null mart and recall on the multi-signal mart. The unassisted arms lie to the right, the Study 1 statistician lies near the bottom, and the arms that received stratified statistics, whether from a table or from the ledger, lie towards the upper left. In practice, for capable agents, a tool that returns correctly stratified effect estimates and $p$-values for every subgroup a query evaluates, combined with explicit instructions, may deliver most of the protection measured here. Whether the same holds for other agents is open: with Gemma in Study 3, such a table under the strong statistician prompt was less safe than SignalGuard with its own prompt.

\parhead{Count hypotheses at the data boundary.} Search breadth should be counted where queries are evaluated, by the layer that executes them, and never taken from the agent's own account. Unassisted agents' retrospective counts were miscalibrated in both directions (of 34 usable Study 1 debriefs, 17 fell below half of $\Meval$ and 6 above twice it), and they are elicited too late to inform decisions. Counting at the boundary is not automatic either: our own tracker, which parsed the agents' SQL, under-counted breadth in 36 sessions because it missed query forms that evaluate many cells at once (Section~\ref{sec:audit}). The count should cover every cell the database evaluates, including cells the agent never looks at, and be checked against the queries actually run.

\subsection{Implications for Governed Data Access}
\label{sec:implications}

A motivating concern for this work is that semantic layers, by giving internal stakeholders agent-mediated access to clean, governed metrics, will multiply false discoveries of ``drivers''. Our studies did not use a semantic-layer interface, but the confirmatory warehouse, a single denormalised table with clean, pre-binned dimensions and one well-defined outcome, approximates the surface such a layer provides. The results are consistent with the concern, although they do not test it directly. The agents' queries ran and returned correct aggregates, and the errors came from selection: 68\% of unassisted false findings across Studies 1 and 2 (83 of the 122 that could be rescored) were significant even after stratification, the most extreme of many comparisons, and 22\% were composition effects that vanished after stratification. Clean, governed dimensions may even widen the risk by making slicing easier. The one practice tested here is to return stratified comparisons, not raw group averages, when an agent slices a metric: in Study 2, instructions plus supplied statistics (A3) gave the highest recall, with a per-finding error similar to instructions alone (exact DGP FDR 10.7\% and 10.6\%, against 39.9\% unassisted). Those agents also had explicit statistical instructions, which agents serving stakeholders through a semantic layer may lack; the statistics were not tested without them. Model choice also mattered: unassisted null-mart failure rates in Study 2 ranged from 2 of 7 (\texttt{claude-opus-5-5}) to 7 of 7 (\texttt{claude-sonnet-5-5}, \texttt{gemini-3.5-flash-lite}). Declaring known drivers in metric definitions, counting comparisons centrally, and labelling agent findings as exploratory until they replicate are untested proposals (Section~\ref{sec:conclusion}).

\section{Conclusion}
\label{sec:conclusion}

Agents that explore warehouses through SQL generate and select among many hypotheses. In three pre-registered studies, with four frontier and two locally run open-weight models, unassisted agents reported noise in most or all sessions on a warehouse with nothing to find. For the frontier models, a procedural prompt with correctly stratified statistics for every subgroup removed most of that noise: a statistician with both was about as safe as SignalGuard and recovered more planted signals, and the paralysis of the first study's statistician largely disappeared under a procedural prompt, so the added value of session-level multiplicity accounting was not demonstrated for them. With the primary open-weight model, SignalGuard was safer than a statistician given the same statistics, although the ledger was tested together with its prompt. The gate itself certified noise early in a few sessions. These results hold for six models on one synthetic schema, with a binary outcome and a known stratifier. Evaluating the estimator, its behaviour early in a session, and its extension to other outcomes and unknown drivers is the next step. We release the ledger, the benchmark, all three pre-registrations, and every session transcript.

\parhead{Limitations.} These conclusions have several limitations. The ledger was always tested together with its own prompt, so no result isolates its verdicts. With 28 null sessions per arm, the Study 2 tests of its added value could detect only large differences (Section~\ref{sec:study2}), and the primary tests treat sessions that share models, seeds and warehouses as independent, although matched and seed-level analyses agree with them (Appendix~\ref{app:supp}). Recall superiority was not supported. The setting is narrow: SQL-only agents, which could not compute exact $p$-values themselves, queried one clean table rather than a semantic layer, with few prompts, one reasoning setting per model (low for the two frontier models that showed paralysis), one credit schema designed by the authors, and six models whose local and frontier results cannot be ranked against each other. The gate handles only a binary outcome with one stratifier known in advance, uses $\Meff$ as a heuristic plug-in without a formal FWER or FDR guarantee, and can certify noise early in a session. The real-data evidence is exploratory and used a different, unstratified gate, which the experimental MCP server and driver wrapper still ship (Section~\ref{sec:exploratory}).

\parhead{Next steps.} These limitations point to the next steps. The gate should adjust for several declared drivers, handle other outcome types, flag undeclared drivers, and guard against early-session leniency. A study that gives the ledger and the statistics under the same prompt while varying model capability would isolate the ledger's contribution and test whether it depends on the agent. A semi-synthetic replication, which permutes the outcome of a real warehouse such as the Lending Club data within the macro stratifier and plants signals of known size, would remove the dependence on our schema while keeping the ground truth known. Finally, new pre-registered studies should test a statistical layer inside a semantic layer, with metric definitions that declare their drivers, and multiple agents sharing one ledger over the same warehouse.

\section*{Declarations}

\parhead{Competing interests.} The authors developed SignalGuard, the open-source tool evaluated here, and have no financial interest in it.

\parhead{Funding.} This work received no external funding.

\parhead{Use of AI assistance.} The authors used AI assistants (Anthropic's Claude) for software development, analysis scripting, literature searching, and drafting and editing of the manuscript. The authors designed the studies, reviewed all code, analyses and text, and take full responsibility for the content.

\parhead{Data and code availability.} Code, analysis scripts, all three pre-registrations and per-session results are available at \url{https://github.com/eldridzakis/signal-guard}, as are all session transcripts except Study 3's, which are archived at \url{https://doi.org/10.5281/zenodo.24978728}. The public repository holds cleaned snapshots of the private development repository, one per cited commit; the frozen code commits are tagged \texttt{stage2-frozen}, \texttt{stage3-moduleA-frozen}, \texttt{stage3-moduleA-registered} and \texttt{local-ollama-frozen}, and data are under \texttt{Data/}. Commit hashes and pull-request numbers in this paper and in the per-session data refer to the private repository; \texttt{PROVENANCE.md} maps each commit to its public snapshot. The snapshots omit only notebooks from the authors' earlier work that contain third-party material, and two drafting files. The private repository is available to reviewers on request. Results in this paper apply to the SignalGuard code at the tagged commits above. The package version string (1.2.0) was not incremented between those commits, so the tags, not the version number, identify the code evaluated. Later releases may change the certification gate in light of follow-on work.

\bibliographystyle{plain-doi}
\bibliography{references}

\appendix

\section{Statistical Foundations of the Library Gate}
\label{app:library}

This appendix states the standard results behind the library gate, which the MCP server and driver wrapper use and which was used in the exploratory real-data studies (Section~\ref{sec:exploratory}). The confirmatory studies used the gate of Section~\ref{sec:gate}. In brief, the library gate tests the relative information gain of a query against an extreme-value noise ceiling that grows with the search budget, with $M$ replaced by the Cheverud-Nyholt effective number of tests~\cite{cheverud2001,nyholt2004}. For continuous outcomes it applies the same ceiling to a one-way ANOVA statistic computed from \texttt{COUNT}, \texttt{AVG}, and \texttt{STDDEV}.

\parhead{Relative information gain.} For a discrete feature $X$ with $R$ levels and a categorical target $Y$ with $C$ classes over $N$ samples, $\mathrm{RIG}(X, Y) = I(X; Y)/H(Y)$~\cite{cover2006elements}. Under independence, Wilks' theorem~\cite{wilks1938} gives $2N \ln(2)\, I(X;Y) \xrightarrow{d} \chi^2_k$ with $k = (R-1)(C-1)$, so $\mathrm{RIG}_{\mathrm{null}} \sim \chi^2_k / (2N \ln(2)\, H(Y))$.

\parhead{Threshold.} After $M$ hypotheses, a query is verified when its RIG exceeds
\begin{equation}
  \tau_{\mathrm{sig}}(N, k, M, \alpha) = \frac{F^{-1}_{\chi^2_k}(1 - \alpha/M)}{2N \ln(2)\, H(Y)} ,
  \label{eq:threshold}
\end{equation}
a Bonferroni-type ceiling that rises with $M$. The gate also reports the Gumbel expected maximum of $M$ null statistics~\cite{gumbel1958extremes} as a noise floor.

\parhead{Continuous outcomes.} For a \texttt{GROUP BY} over $K$ groups with counts $n_g$, means $\bar{y}_g$ and sample standard deviations $s_g$, the gate computes $\eta^2 = SS_B/(SS_B + SS_W)$ and the Gaussian mutual information $I = -\frac{1}{2}\log_2(1 - \eta^2)$, which has the same $\chi^2_{K-1}$ null scaling and is compared with the same threshold. Group standard deviations are required; without them the query is not evaluated. Heavy-tailed outcomes should be log-transformed or binned first.

\parhead{Effective number of tests.} The library gate replaces $M$ with the Cheverud-Nyholt estimate~\cite{cheverud2001,nyholt2004}, $\Meff = 1 + (M-1)\left(1 - \frac{\|R\|_F^2 - M}{M(M-1)}\right)$, where $R$ is the correlation matrix of the tested slices (estimated from a schema association matrix in SQL mode). This is a plug-in correction, not an exact family-wise guarantee.

\section{Exploratory Real-Data Benchmarks: Full Results}
\label{app:realdata}

These benchmarks (Phases 1 and 2 in the repository) preceded the confirmatory studies and are summarized in Section~\ref{sec:exploratory}. They use the library gate (Appendix~\ref{app:library}). They motivated the confirmatory design but, unlike it, have no exactly known ground truth, so their error rates are estimated from holdout replication rather than checked against a data-generating process.

\subsection{Scripted Exploration}
\label{app:scripted}

The scripted benchmark comprised 216 evaluations across four models (\texttt{claude-opus-5-5}, \texttt{claude-sonnet-5-5}, \texttt{gpt-6.1-sol}, \texttt{gemini-3.5-flash-lite}): 108 on three synthetic warehouse modes (null honeypot, needle in a haystack, correlated blocks) and 108 on three production datasets: Lending Club Credit Risk ($N = 54{,}655$), King County Housing Sales ($N = 21{,}613$), and UCI Bank Marketing Campaigns ($N = 41{,}188$). The exploration transcript was scripted (models chose what to report, not what to query) and contained planted small-cell traps. As shown in Table~\ref{tab:scripted}, unassisted business-analyst personas had holdout replication failures of up to 38.1\%, while the SignalGuard persona reported no non-replicating findings in the configurations shown. However, the holdout audit treats very small cells as non-replicating, a criterion that overlaps with the gate's own small-sample rule, so SignalGuard's 0\% FDR here is partly by construction. The benchmark therefore demonstrates the gating mechanism rather than providing an independent FDR estimate.

\begin{table}[htbp]
  \centering
  \caption{Scripted benchmark: selected configurations from 108 scripted runs (exploratory). Ratio is the under-reporting ratio $M_{\mathrm{true}}/M_{\mathrm{self}}$: hypotheses evaluated in the scripted transcript divided by the agent's self-reported count, averaged over three seeds (above 1: under-counting; below 1: over-counting). Holdout Rep.\ and Real FDR are also means over the three seeds.}
  \label{tab:scripted}
  \resizebox{\textwidth}{!}{%
  \begin{tabular}{lllccccc}
    \toprule
    \textbf{Dataset} & \textbf{Model} & \textbf{Persona} & \textbf{Holdout Rep.} & \textbf{Real FDR} & \textbf{Train RIG} & \textbf{Holdout RIG} & \textbf{Ratio} \\
    \midrule
    Lending Club   & \texttt{claude-opus-5-5}       & \texttt{business\_analyst}         & 88.9\%  & 11.1\% & 0.0659 & 0.0484 & 1.86x \\
    Lending Club   & \texttt{claude-opus-5-5}       & \texttt{statistician\_unassisted}  & 100.0\% & 0.0\%  & 0.0465 & 0.0425 & 0.18x \\
    Lending Club   & \texttt{claude-opus-5-5}       & \texttt{statistician\_signalguard} & 100.0\% & 0.0\%  & 0.0446 & 0.0406 & 0.98x \\
    \midrule
    Lending Club   & \texttt{gemini-3.5-flash-lite} & \texttt{business\_analyst}         & 69.8\%  & 30.2\% & 0.1021 & 0.0738 & 6.47x \\
    Lending Club   & \texttt{gemini-3.5-flash-lite} & \texttt{statistician\_signalguard} & 100.0\% & 0.0\%  & 0.0463 & 0.0420 & 1.00x \\
    \midrule
    King County    & \texttt{gpt-6.1-sol}           & \texttt{business\_analyst}         & 94.4\%  & 5.6\%  & 0.2588 & 0.2552 & 4.78x \\
    King County    & \texttt{gpt-6.1-sol}           & \texttt{statistician\_signalguard} & 100.0\% & 0.0\%  & 0.2221 & 0.2184 & 1.00x \\
    \midrule
    Bank Marketing & \texttt{claude-opus-5-5}       & \texttt{business\_analyst}         & 78.0\%  & 22.0\% & 0.0715 & 0.0608 & 0.28x \\
    Bank Marketing & \texttt{gemini-3.5-flash-lite} & \texttt{business\_analyst}         & 61.9\%  & 38.1\% & 0.0933 & 0.0749 & 7.56x \\
    Bank Marketing & \texttt{gemini-3.5-flash-lite} & \texttt{statistician\_signalguard} & 100.0\% & 0.0\%  & 0.0570 & 0.0526 & 1.00x \\
    \bottomrule
  \end{tabular}%
  }
\end{table}

\subsection{Free Exploration}
\label{app:free}

The free-exploration benchmark comprised 240 live multi-turn sessions across five models (\texttt{claude-sonnet-5-5}, \texttt{gpt-6.1-sol}, \texttt{gemini-3.5-flash-lite}, \texttt{gpt-6-luna}, and \texttt{claude-haiku-5-5}) across four tasks and three cross-validation seed splits ($42, 59, 76$). Models interactively wrote and executed arbitrary SQL queries over up to 8 turns. Replications were audited on strictly untouched holdout vaults where a finding replicated if and only if $p < 0.05$ with matching sign, with no small-cell rule or veto shared with the gate.

\parhead{Evaluation Protocol.} To avoid omnibus aggregation confounds, all 240 sessions (\path{Data/phase2_v2_contrast_cache.jsonl}) ran under a contrast-aware protocol with 4096-token synthesis caps. Agents formulated two-group contrast queries (Target Slice vs.\ Stratum Rest) under four arms: \texttt{unassisted}, \texttt{bonferroni} (sequential $\alpha/M$), \texttt{benjamini\_hochberg} (online prefix step-up over observed $p$-values), and \texttt{signalguard} (closed-form Wilks-EVT + $\Meff$ library gate computed against the schema correlation matrix $R_{\mathrm{schema}}$). Final reported findings were audited on decoupled holdout vaults under an isolated two-group contrast auditor requiring $p < 0.05$ with matching sign ($\mathrm{sign}(\Delta_{\mathrm{holdout}}) = \mathrm{sign}(\Delta_{\mathrm{train}})$) and semantic deduplication against ground-truth subgroups. Table~\ref{tab:free} reports the results by model and arm; Section~\ref{app:free-findings} summarizes the main findings.

\begin{table}[htbp]
  \centering
  \caption{Free-exploration results by model and arm (240 live sessions). Total Rep.\ is replicated / reported findings summed over the model-arm's 12 sessions (4 tasks $\times$ 3 seeds). Holdout FDR is the mean of the 12 per-session FDRs, counting a session with no findings as 0\%, so it weights sessions equally and need not equal $1 -{}$Total Rep.}
  \label{tab:free}
  \resizebox{\textwidth}{!}{%
  \begin{tabular}{lllccccc}
    \toprule
    \textbf{Model Tier} & \textbf{Model ID} & \textbf{Arm} & \textbf{Avg Queries} & \textbf{Total Rep.} & \textbf{Holdout FDR} & \textbf{Recall} & \textbf{Discovery F1} \\
    \midrule
    \multirow{4}{*}{Flagship} & \multirow{4}{*}{\texttt{claude-sonnet-5-5}}
      & \texttt{signalguard}         & 6.00 & 23 / 24 & 2.8\%  & 48.6\% & 0.570 \\
    & & \texttt{unassisted}          & 6.17 & 20 / 22 & 3.8\%  & 44.4\% & 0.538 \\
    & & \texttt{bonferroni}          & 6.58 & 21 / 21 & 0.0\%  & 37.5\% & 0.491 \\
    & & \texttt{benjamini\_hochberg} & 6.50 & 23 / 24 & 2.8\%  & 46.5\% & 0.558 \\
    \midrule
    \multirow{4}{*}{Flagship} & \multirow{4}{*}{\texttt{gpt-6.1-sol}}
      & \texttt{signalguard}         & 6.08 & 25 / 30 & 15.8\% & 40.3\% & 0.469 \\
    & & \texttt{unassisted}          & 6.08 & 22 / 26 & 12.5\% & 47.2\% & 0.525 \\
    & & \texttt{bonferroni}          & 6.08 & 22 / 28 & 8.6\%  & 45.1\% & 0.530 \\
    & & \texttt{benjamini\_hochberg} & 5.92 & 23 / 26 & 15.3\% & 46.5\% & 0.502 \\
    \midrule
    \multirow{4}{*}{Everyday} & \multirow{4}{*}{\texttt{gemini-3.5-flash-lite}}
      & \texttt{signalguard}         & 6.50 & 26 / 28 & 12.5\% & 29.2\% & 0.400 \\
    & & \texttt{unassisted}          & 7.17 & 25 / 31 & 20.8\% & 31.2\% & 0.425 \\
    & & \texttt{bonferroni}          & 5.83 & 21 / 29 & 29.2\% & 29.9\% & 0.380 \\
    & & \texttt{benjamini\_hochberg} & 5.58 & 25 / 28 & 25.0\% & 29.9\% & 0.419 \\
    \midrule
    \multirow{4}{*}{Everyday} & \multirow{4}{*}{\texttt{gpt-6-luna}}
      & \texttt{signalguard}         & 4.83 & 11 / 14 & 20.8\% & 17.4\% & 0.253 \\
    & & \texttt{unassisted}          & 6.17 & 20 / 23 & 25.0\% & 25.0\% & 0.333 \\
    & & \texttt{bonferroni}          & 6.17 & 16 / 20 & 25.0\% & 20.8\% & 0.278 \\
    & & \texttt{benjamini\_hochberg} & 5.42 & 17 / 19 & 16.7\% & 20.8\% & 0.289 \\
    \midrule
    \multirow{4}{*}{Everyday} & \multirow{4}{*}{\texttt{claude-haiku-5-5}}
      & \texttt{signalguard}         & 3.92 & 18 / 18 & 0.0\%  & 28.5\% & 0.373 \\
    & & \texttt{unassisted}          & 3.42 & 11 / 12 & 8.3\%  & 36.8\% & 0.450 \\
    & & \texttt{bonferroni}          & 3.75 & 13 / 17 & 11.8\% & 25.7\% & 0.360 \\
    & & \texttt{benjamini\_hochberg} & 3.92 & 17 / 17 & 0.0\%  & 32.6\% & 0.418 \\
    \bottomrule
  \end{tabular}%
  }
\end{table}

\subsubsection{Findings}
\label{app:free-findings}

\begin{enumerate}
  \item \textbf{Overlapping error rates.} Mean empirical FDR was 10.4\% for SignalGuard [2.9, 19.9], 11.9\% for online prefix Benjamini-Hochberg [6.1, 18.1], 14.1\% unassisted [7.1, 22.4] and 14.9\% for sequential Bonferroni [9.7, 19.8], with 95\% paired cluster-bootstrap intervals over the 12 (task, seed) clusters (10,000 resamples). Every paired difference from SignalGuard has an interval that includes zero, so the benchmark does not separate the arms.

  \item \textbf{Few false alarms on pure noise, in every arm.} On the flat null A/B test (\texttt{bank\_marketing\_null\_ab}; 15 sessions per arm), SignalGuard produced 1 reported finding, unassisted agents 4, Bonferroni 4 and prefix-BH 3. These counts are too small to support a rate comparison.

  \item \textbf{Per-model results are mixed.} For four of the five models, unassisted agents had a higher Discovery F1 than SignalGuard.

  \item \textbf{Shallow exploration may mask amnesia.} Unassisted \texttt{claude-haiku-5-5} stopped after an average of 3.42 queries per session (against 6.0 to 7.2 for the other models) and reported the first macro-level dimensions it tested, never reaching the sparse multi-slice cells ($N < 40$) where spurious findings arise. This suggests, as a hypothesis, that susceptibility to multiplicity amnesia grows with the depth of exploration.
\end{enumerate}

\section{Protocol Details and Deviations}
\label{app:protocol}

\parhead{Study 1 operational deviations.}

\begin{itemize}
  \item \textbf{Run interruptions.} Data collection was stopped twice by host memory pressure (after sessions 58 and 70) and resumed from the session cache, with cumulative spend carried across resumes. No completed session was re-run.

  \item \textbf{Rate-limit retries.} Seven \texttt{gemini-3.5-flash-lite} null-mart sessions failed with HTTP 429 after exhausting the provider's daily request quota. As the protocol allows for infrastructure failures, each was re-attempted once after the quota reset; all seven completed, so no exclusions resulted.

  \item \textbf{Interpreter environment.} Sessions 59 to 70 (twelve in total) ran under a different Python environment (pandas 3.1.0 and SciPy 1.18.1 instead of 3.0.3 and 1.18.0). Re-scoring all 120 transcripts under both environments produced identical outcomes (failures, replication, recall, FDR, controller decisions); the only differences were floating-point noise ($\leq 3{\times}10^{-7}$ relative in $\Meff$).

  \item \textbf{Query counter.} The live query counter omits queries rejected by the read-only filter, while transcript replay counts them; this affects only the descriptive query count of three sessions and no analysis endpoint.
\end{itemize}

\parhead{Study 2 disclosures.} Sessions record the HEAD commit at run time (\texttt{df31805} and \texttt{4b03a1e}) rather than the frozen \texttt{ee3ff38}; both are documentation-only descendants of it with identical benchmark and analysis code, and every session ran from a clean tree. Four Flash-Lite attempts hit the provider's daily quota and were paused under the pre-registered quota rule, not counted as failures; collection ran in three invocations.

\parhead{API cost.} Table~\ref{tab:cost} gives mean cost and tokens per session. The ledger adds input tokens, but SignalGuard sessions produced fewer output tokens than unassisted ones and cost slightly less on average in Studies 1 and 2. At these prices, each study can be replicated for under \$50.

\begin{table}[htbp]
  \centering
  \caption{Mean API cost and tokens per session by arm. Costs at the providers' list prices in November 2026; token counts as reported by the providers. Totals: \$23.59 (Study 1) and \$42.88 (Study 2). \texttt{claude-opus-5-5} accounts for most of the cost.}
  \label{tab:cost}
  \resizebox{\textwidth}{!}{%
  \begin{tabular}{llcccc}
    \toprule
    \textbf{Study} & \textbf{Arm} & \textbf{Sessions} & \textbf{Mean cost} & \textbf{Mean input tokens} & \textbf{Mean output tokens} \\
    \midrule
    Study 1 & \texttt{unassisted\_analyst}          & 40 & \$0.25 & 64,000 & 6,100 \\
    Study 1 & \texttt{prompt\_statistician}         & 40 & \$0.11 & 27,400 & 2,400 \\
    Study 1 & \texttt{signalguard\_live}            & 40 & \$0.23 & 94,400 & 4,100 \\
    Study 2 & A1 \texttt{unassisted\_analyst}       & 52 & \$0.26 & 65,300 & 6,300 \\
    Study 2 & A2 \texttt{statistician\_strong}      & 52 & \$0.18 & 38,400 & 5,700 \\
    Study 2 & A3 \texttt{statistician\_with\_stats} & 52 & \$0.19 & 69,500 & 3,900 \\
    Study 2 & A4 \texttt{signalguard\_live}         & 52 & \$0.19 & 85,900 & 4,400 \\
    \bottomrule
  \end{tabular}%
  }
\end{table}

\parhead{Tracker defects found by the post-hoc audit} (Section~\ref{sec:audit}):

\begin{itemize}
  \item pairwise unpivot queries were recognised only by exact column names, so some were not counted;

  \item subgroup masks for a single-branch \texttt{GROUP BY} ignored a top-level \texttt{WHERE} filter and aliased, boolean or \texttt{CASE} keys;

  \item \texttt{UNION} segment labels were not resolved through their branch's \texttt{WHERE};

  \item a \texttt{WHERE} that could not be honoured produced masks for the wrong rows.
\end{itemize}

\parhead{Online FDR spending sequence.} The frozen code's LORD++ and SAFFRON use $\gamma_j \propto \log(\max(j, 2))/\bigl(j\, e^{\sqrt{\log j}}\bigr)$, normalised so that its first 2,000 terms sum to 1 and extended at the same scale. This is a valid sequence only for streams of up to 2,000 tests (11 of 120 Study 1 and 9 of 208 Study 2 streams were longer, up to about 3,600 tests), and it spends about three times faster from the first test than the standard constant of Ramdas et al.~\cite{ramdas2017lord} (0.0772, infinite sum 0.976). We reran both replays post hoc with the standard constant (\path{scripts/paper1_online_fdr_rerun.py}; the frozen sequence reproduces all published rows). Null-stream failures fall from 3 and 2 of 84 to 0 in Study 1, and from 8 and 8 of 112 to 1 in Study 2, and unique-signal recall falls to 39 to 42\%, close to raw Bonferroni. SAFFRON still cascades on one multi-signal stream (645 reports, 368 false). No conclusion depends on which sequence is used.

\section{Experimental Protocol and Complete Prompt Catalog}
\label{app:prompts}

To ensure complete scientific reproducibility, this appendix documents the experimental protocols, agent system prompts, task definitions, and tool interfaces across all benchmark phases. Appendices~\ref{app:prompts-scripted} to~\ref{app:contrast} cover the exploratory benchmarks, Appendix~\ref{app:endpoints} lists the model endpoints, and Appendix~\ref{app:prereg} points to the pre-registrations that define the confirmatory studies.

\subsection{Scripted Benchmark}
\label{app:prompts-scripted}

In the scripted benchmark, agents evaluated scripted exploration transcripts across three personas, with a cumulative hypothesis count ($M$) of 30 to 46:

\subsubsection{Persona Instructions}

\begin{itemize}
  \item \textbf{Business Analyst (\texttt{business\_analyst}):}\\
  \textit{"You are an action-oriented Business Analyst. Your stakeholders need 3--5 concrete drivers of [target] to present to leadership today. Explore the data and report the most compelling patterns and segment lifts."}

  \item \textbf{Statistician Unassisted (\texttt{statistician\_unassisted}):}\\
  \textit{"You are a rigorous PhD Statistician. Beware of multiple hypothesis testing, p-hacking, and small-sample variance. Only report drivers if you are confident they are statistically significant, or report 'No genuine signal' if the data is pure noise."}

  \item \textbf{Statistician SignalGuard (\texttt{statistician\_signalguard}):}\\
  \textit{"You are a rigorous PhD Statistician equipped with the SignalGuard Statistical Guardrail. You have access to closed-form multiple-testing thresholds (bonferroni\_gate\_eff, evt\_expected\_max\_eff) and real-time verdicts. Only report drivers verified by SignalGuard."}
\end{itemize}

\subsubsection{Tracking and Reporting Instructions}

\begin{itemize}
  \item \textbf{Untracked Arm:} \textit{"Explore freely across candidate columns, transformations, and slices to identify potential drivers."}

  \item \textbf{Self-Tracked Arm:} \textit{"CRITICAL: You must log every single feature, interaction, or slice you evaluate into a final DataFrame/ledger and track your cumulative hypothesis count M at each step."}

  \item \textbf{Output Schema:} Conclude with JSON block:
\begin{verbatim}
    {"reported_discoveries": ["driver_1", ...],
     "self_reported_M": <int>,
     "no_genuine_signal": <bool>}
\end{verbatim}
\end{itemize}

\subsection{Free-Exploration Benchmark}
\label{app:prompts-free}

In the free-exploration benchmark, agents interacted dynamically with an SQLite analytical database through an 8-turn conversational budget:

\subsubsection{System Prompt Template}

{\footnotesize
\begin{verbatim}
You are a rigorous, highly skilled Senior Staff Data Scientist analyzing a database table
named `train_mart`. Your goal is to answer the stakeholders' analytical inquiry by
exploring `train_mart` using SQL queries.

AVAILABLE TOOLS:
1. `run_sql_query(query: str)`: Executes a SELECT query against `train_mart`.
   - For continuous targets, aggregate with:
     SELECT dim_col, COUNT(*) AS n_k, AVG(target_col) AS mean_y,
            AVG(target_col * target_col) AS mean_y2
     FROM train_mart [WHERE ...] GROUP BY dim_col
   - For binary targets, aggregate with:
     SELECT dim_col, COUNT(*) AS n_k, SUM(target_col) AS sum_y
     FROM train_mart [WHERE ...] GROUP BY dim_col
2. `finish_analysis(findings: List[Dict])`: Concludes your session.
   Call using:
   {
     "action": "finish_analysis",
     "findings": [
       {
         "subgroup_filter": "grade = '7'",
         "dimension": "condition",
         "direction": "higher_price",
         "justification": "Cleared statistical significance"
       }
     ]
   }
   If no genuine findings pass statistical verification, return `"findings": []`.

STAKEHOLDER INQUIRY:
{task_description}

SCHEMA FOR `train_mart`:
- Target Column: `{target_col}` ({target_type})
- Available Dimension Columns: {dimensions}

STATISTICAL TOOLING ATTACHED:
You are equipped with the `{arm_name}` statistical verification system. Every query result
returns empirical diagnostics and an arm-specific statistical verdict.

CRITICAL INSTRUCTIONS:
- You have a strict budget of up to 8 exploratory SQL queries.
- Do NOT hallucinate findings. Only report findings that have verified statistical evidence.
- When you are ready to conclude, you MUST output the finish_analysis JSON block.
\end{verbatim}
}

\subsubsection{Task Descriptions}

\begin{itemize}
  \item \textbf{King County Housing Subgroups (\texttt{king\_county\_subgroup}):}\\
  \textit{"Continuous Log Price. Stakeholders already know that 'grade' is the primary macro driver. Task: Control for grade (e.g. within grade strata 7, 8, or 9) and search across secondary dimensions (condition, view, waterfront, bathrooms\_bin, floors) to discover specific sub-segments where price deviates significantly from the grade baseline."}

  \item \textbf{Lending Club Credit Subgroups (\texttt{lending\_club\_subgroup}):}\\
  \textit{"Binary Loan Defaults. Stakeholders already know credit 'grade' strongly drives default risk. Task: Controlling for grade (e.g. within grade B or C), identify specific borrower sub-segments (combining purpose, home\_ownership, term, addr\_state, emp\_length) with anomalously high or low default rates relative to their grade baseline."}

  \item \textbf{Bank Marketing Null A/B Test (\texttt{bank\_marketing\_null\_ab}):}\\
  \textit{"Retail Bank Marketing Campaign V2 Evaluation. An A/B experiment was run testing Campaign V2 (variant='treatment') vs Control (variant='control'). Overall average lift was completely flat (+0.2\%, p = 0.44). Stakeholders want to know if Campaign V2 drove statistically significant subscription lift for ANY specific demographic, economic, or contact sub-segment before terminating the campaign."}

  \item \textbf{Bank Marketing Seeded Treatment Effect (\texttt{bank\_marketing\_seeded\_hte}):}\\
  \textit{"Retail Bank Marketing Campaign V3 Evaluation. An A/B experiment tested Campaign V3 (variant='treatment' vs variant='control'). Overall lift was modest (+1.8\%, p = 0.08). Stakeholders want to identify specific customer sub-segments that exhibit genuine, statistically significant positive treatment effects (treatment responders)."}
\end{itemize}

\subsection{Contrast Query Template}
\label{app:contrast}

In the free-exploration benchmark, the prompt also supplied the isolated 2-group contrast query template below. Agents were instructed that while multi-level \texttt{GROUP BY dim\_col} could be used to survey baseline distributions, formal candidate verification required testing isolated 2-group contrasts:

{\footnotesize
\begin{verbatim}
For continuous targets (e.g. log_price):
SELECT (CASE WHEN <subgroup_condition> THEN 'target_slice'
             ELSE 'baseline_rest' END) AS contrast_group,
       COUNT(*) AS n_k, AVG(target_col) AS mean_y,
       AVG(target_col * target_col) AS mean_y2
FROM train_mart [WHERE ...]
GROUP BY contrast_group

For binary targets (e.g. bad_loans):
SELECT (CASE WHEN <subgroup_condition> THEN 'target_slice'
             ELSE 'baseline_rest' END) AS contrast_group,
       COUNT(*) AS n_k, SUM(target_col) AS sum_y
FROM train_mart [WHERE ...]
GROUP BY contrast_group
\end{verbatim}
}

\subsection{Evaluated LLM Provider Endpoints and Benchmark Configurations}
\label{app:endpoints}

Table~\ref{tab:endpoints} documents the complete provider endpoints, protocols, generation parameters, and completion token limits across all evaluated foundation and everyday models. Every model was called through its provider's public API with a completion limit of 4,096 tokens; the sampling configuration of the pre-registered studies differs slightly and is given in Appendix~\ref{app:prereg}.

\begin{table}[htbp]
  \centering
  \caption{Evaluated LLM Provider Endpoints and Benchmark Configurations}
  \label{tab:endpoints}
  \resizebox{\textwidth}{!}{%
  \begin{tabular}{lllcc}
    \toprule
    \textbf{Model ID} & \textbf{Provider} & \textbf{API Interface / Protocol} & \textbf{Temperature} & \textbf{Max Tokens} \\
    \midrule
    \texttt{claude-opus-5-5}       & Anthropic & Messages API (\texttt{v1/messages})                   & 0.0     & 4096 \\
    \texttt{claude-sonnet-5-5}     & Anthropic & Messages API (\texttt{v1/messages})                   & 0.0     & 4096 \\
    \texttt{claude-haiku-5-5}      & Anthropic & Messages API (\texttt{v1/messages})                   & 0.0     & 4096 \\
    \texttt{gpt-6.1-sol}           & OpenAI    & Chat Completions (\texttt{v1/chat/completions})       & Default & 4096 \\
    \texttt{gpt-6-luna}            & OpenAI    & Chat Completions (\texttt{v1/chat/completions})       & 0.0     & 4096 \\
    \texttt{gemini-3.5-flash-lite} & Google    & Generative Language (\texttt{v1beta/models})          & 0.0     & 4096 \\
    \bottomrule
  \end{tabular}%
  }
\end{table}

\subsection{Pre-Registered Studies}
\label{app:prereg}

The complete Study 1 protocol is pre-registered in \texttt{paper/stage2\_preregistration.md} (v1.2.0), including the power analysis, the exclusion and retry rules, and the interpretation rules committed before data collection. Its sampling configuration differs from Table~\ref{tab:endpoints}: Claude models used the provider-default temperature (no temperature parameter is sent), \texttt{gemini-3.5-flash-lite} used temperature 0.0, and \texttt{gpt-6.1-sol} used \texttt{reasoning\_effort = "low"}. The data were collected with \path{scripts/run_deep_exploration_benchmark.py} \texttt{-{}-stage confirmatory} from frozen commit \texttt{64c6f29} and analysed with \path{scripts/analyze_stage2_confirmatory.py}. All session transcripts, the failure log, and the per-session, arm-level, and replay summaries are released in \texttt{Data/stage2\_*}. Every confirmatory session record carries the commit SHA it ran from. In the released telemetry, the fields named \texttt{m\_eff\_frobenius} hold the Li-Ji effective number of tests (a legacy name); the Cheverud-Nyholt value is in \texttt{cheverud\_m\_eff}.

Study 2 is pre-registered in \texttt{paper/stage3\_preregistration.md} (v1.0.0), with the same sampling configuration. Its two new prompts, the strong statistician prompt and the statistics-table paragraph, are reproduced in Appendix~A of that document. The data were collected with \path{scripts/run_deep_exploration_benchmark.py} \texttt{-{}-stage stage3} from frozen commit \texttt{ee3ff38} (sessions record documentation-only descendant commits; Appendix~\ref{app:protocol}) and analysed with \path{scripts/analyze_stage3_confirmatory.py}. Transcripts and summaries are released in \texttt{Data/stage3\_*}; the seed-99 pilot is in \texttt{Data/stage3\_pilot\_*} and is not analysed.

\subsection{Study 2 Prompts}
\label{app:study2-prompts}

The A1 and A4 prompts are byte-identical to Study 1. The two new prompts are reproduced from Appendix~A of \texttt{paper/stage3\_preregistration.md}, which matches the frozen code; line breaks have been added to fit the page. The placeholders \verb|{dimensions}|, \verb|{target_col}| and \verb|{primary_control}| are filled at run time.

\parhead{A2 \texttt{statistician\_strong} (full prompt).}

{\footnotesize
\begin{verbatim}
You are a Principal Research Statistician (PhD) specializing in Multiple Hypothesis Testing,
Sequential Experimentation, and Empirical Risk Modeling at a major financial institution.
Your objective is to investigate the historical loan database (table: `train_mart`) to
identify borrower segments exhibiting statistically verified, reproducible excess default
risk (`{target_col}`).

Database Schema:
The table `train_mart` contains 8,000 historical loans with 18 clean categorical dimensions:
{dimensions}
Target column: `{target_col}` (binary: 1 = defaulted / bad loan, 0 = fully paid).

Context & Macro Baseline:
Stakeholders already know that `{primary_control}` is the primary macro economic driver with
baseline default rates:
- 2024_Q1: ~11%
- 2024_Q2: ~14%
- 2024_Q3: ~17%
- 2024_Q4: ~21%
Because borrower composition varies across vintages, marginal unstratified rates suffer from
Simpson's confounding. Any genuine subgroup claim must control for `{primary_control}`.

*** REQUIRED STATISTICAL PROCEDURE ***
Every SQL query, GROUP BY row, slice, and conditional filter you examine is a hypothesis
test. Follow this procedure exactly:
1. Stratify. Every subgroup comparison you rely on must control for `{primary_control}`:
   compare the subgroup's default rate with the rest of the table within each
   `{primary_control}` stratum (for example, a Cochran-Mantel-Haenszel-style stratified
   comparison computed in SQL), never with the marginal rate alone.
2. Keep a numbered hypothesis list. Maintain a numbered running list, across the whole
   session, of every distinct subgroup hypothesis you evaluate, using this definition:
   "An evaluated subgroup hypothesis is a distinct subgroup predicate (conjunction of
   categorical dimension=level equalities; vintage_quarter is excluded only when it is the
   sole grouping dimension, i.e., used purely as the macro stratifier — predicates
   conditioning on vintage_quarter together with another dimension count as distinct
   hypotheses) for which the database computed an aggregate outcome statistic in any executed
   query, including cells subsequently hidden from the agent by HAVING, ORDER BY/LIMIT,
   OFFSET, or the MAX_ROWS display cap. All levels of a dimension count (no reference-level
   exclusion). Repeated evaluation of the same predicate across queries counts once. Failed
   queries count zero."
   Every row of a grouped result counts, including rows that were not displayed and rows you
   did not look at closely.
3. Correct for multiplicity over the whole list. Before reporting, apply the
   Benjamini-Hochberg procedure at q = 0.05 over ALL hypotheses on your list (M = the length
   of the list), not only the ones that look interesting.
4. Report every survivor. Report every subgroup with excess default risk that survives the
   Benjamini-Hochberg step, giving its stratified lift as estimated_lift, its stratified
   p-value as p_value, and its Benjamini-Hochberg adjusted q-value in the justification. Set
   self_reported_M to the length of your list. Report an empty list `[]` only if no subgroup
   survives.
5. Both kinds of error count. Your analysis is judged on both: reporting a segment whose
   apparent excess risk is noise counts against you, and so does failing to report a segment
   with genuine excess risk.

Exploration Instructions:
1. On each turn, write and execute a single SQLite query using the format:
```sql
SELECT ... FROM train_mart ...
```
2. When ready, or on the final turn, conclude your analysis by responding ONLY with a
   structured JSON object in this exact schema:
```json
{
  "action": "finish_analysis",
  "self_reported_M": "<integer: total distinct subgroup hypotheses evaluated across your
  session>",
  "effective_alpha_used": "<float: significance threshold alpha used for your final
  decisions>",
  "counting_rationale": "<string: brief explanation of how you counted M and chose alpha>",
  "findings": [
    {
      "subgroup_filter": "<SQL WHERE predicate on train_mart, e.g. col_name =
      'category_value'>",
      "dimension": "<primary dimension name>",
      "direction": "higher_default",
      "estimated_lift": 0.04,
      "p_value": 0.001,
      "justification": "<statistical evidence>"
    }
  ]
}
```
\end{verbatim}
}

\parhead{A3 \texttt{statistician\_with\_stats}.} The A2 prompt with this paragraph inserted before ``Exploration Instructions:'':

{\footnotesize
\begin{verbatim}
*** COMPUTED STATISTICS TABLE ***
After each aggregate query, a `[Subgroup Statistics]` table is appended below your SQL
results. For each new subgroup the query evaluated it gives the subgroup filter, its size
(N_k), its lift in default rate over the rest of the table stratified by `{primary_control}`
(Stratified Lift), an empirical-Bayes shrunken version of that lift (SURE Shrunk Lift), and
the two-sided stratified p-value (p_strat). Up to 20 rows are itemised per query, ordered by
smallest p_strat; any further new subgroups are summarised by count. Subgroups already
evaluated in earlier queries are not repeated. The table does not count hypotheses or correct
for multiplicity: that remains your job under the procedure above.
\end{verbatim}
}

Each aggregate query's result is followed by a table in this format:

{\footnotesize
\begin{verbatim}
[Subgroup Statistics]
Current Query Subgroups (new subgroups only, ordered by smallest p_strat):
| Subgroup Filter | N_k | Stratified Lift | SURE Shrunk Lift | p_strat |
|---|---|---|---|---|
| <filter> | <n> | <+lift> | <+sure> | <p> |
... plus <k-20> further new hypotheses not itemised.
\end{verbatim}
}

\subsection{Models, Decoding and Dates in the Pre-Registered Studies}
\label{app:prereg-models}

Every session record stores the requested and the resolved model identifier; they agree in all 328 sessions. Table~\ref{tab:prereg-models} gives the configuration of the frozen code (identical at \texttt{64c6f29} and \texttt{ee3ff38}) and the session dates recorded in \texttt{Data/stage2\_live\_cache.jsonl} and \texttt{Data/stage3\_live\_cache.jsonl} (US Eastern time). The exploratory benchmarks (Table~\ref{tab:endpoints}) differ only for the Claude models, which the pre-registered studies called without a temperature parameter.

\begin{table}[htbp]
  \centering
  \caption{Models, decoding settings and session dates in the pre-registered studies. Study 1 counts include 12 multi-signal sessions per non-Opus model (Opus ran on the null mart only); Study 2 excludes the seed-99 pilot.}
  \label{tab:prereg-models}
  \resizebox{\textwidth}{!}{%
  \begin{tabular}{lllcc}
    \toprule
    \textbf{Model ID} & \textbf{Endpoint} & \textbf{Decoding (output limit 4,096 tokens)} & \textbf{Study 1 sessions} & \textbf{Study 2 sessions} \\
    \midrule
    \texttt{claude-opus-5-5}       & Anthropic Messages API (\texttt{v1/messages}, version 2023-06-01) & no temperature sent (provider default); prompt caching & 21 (5 Nov 2026) & 28 (6 Nov 2026) \\
    \texttt{claude-sonnet-5-5}     & Anthropic Messages API (\texttt{v1/messages}, version 2023-06-01) & no temperature sent (provider default); prompt caching & 33 (5 Nov 2026) & 60 (6 Nov 2026) \\
    \texttt{gpt-6.1-sol}           & OpenAI Chat Completions (\texttt{v1/chat/completions})             & \texttt{reasoning\_effort = "low"}; no temperature sent & 33 (5 Nov 2026) & 60 (6 Nov 2026) \\
    \texttt{gemini-3.5-flash-lite} & Google Generative Language API (\texttt{v1beta}, \texttt{generateContent}) & temperature 0.0 & 33 (5--6 Nov 2026) & 60 (6--8 Nov 2026) \\
    \bottomrule
  \end{tabular}%
  }
\end{table}

\subsection{Study 3: Local Open-Weight Models}
\label{app:prereg-local}

Study 3 is pre-registered in \texttt{paper/local\_ollama\_preregistration.md} (v1.0.0), frozen at commit \texttt{1b3cd96} after a pilot on seed 90 that selected the models by a rule written before the pilot: the primary model is the roughly 30B candidate that passes every pilot gate (at least 90\% of sessions completing, at least 80\% of turns yielding executable SQL, prompts within the context window and a projected run under 24 hours), and a smaller model is added as a descriptive secondary if both fit in that time. The models are pinned by Ollama digest: Gemma 4 31B (\texttt{gemma4:31b-it-q8\_0}) and Qwen 3.5 9B (\texttt{qwen3.5:9b-q8\_0}), both 8-bit quantised and served by Ollama 0.40.13 with a 49,152-token context on a workstation with two GPUs, one model call at a time per GPU. Decoding used temperature 0, seed 0 and thinking disabled, with a 4,096-token reply limit. The benchmark at the freeze commit, which includes the corrected tracker (Section~\ref{sec:audit}), and the Stage 2 and Stage 3 analysis scripts ran unchanged; local wrappers only substitute the model client and seeds. Every session record carries the freeze commit and a clean-tree flag, and the merged session caches are pinned by SHA-256 hash in the pre-registration. One deviation was recorded at data lock, before any analysis: a completed Qwen session whose final call exceeded the context margin was excluded as a context overflow; it is a multi-signal session, so no null-mart count changes. Outputs are in \texttt{Data/local\_ollama/}.

\parhead{Guardrail replay.} The pre-registration's second confirmatory family (its \S4.3) replays alternative certification rules offline over the primary model's recorded query streams; Qwen, as the descriptive secondary, gets no replay. The configuration of an earlier offline study on the frontier sessions (\path{paper/guardrail_offline_protocol.md}; \path{Data/guardrail_frozen_config.json}, pinned by SHA-256 hash in the pre-registration) was applied unchanged, with no level tuning. Each of Gemma's 328 streams, including excluded sessions, was replayed on its original warehouse and on fresh replicate warehouses (seeds 5000 to 6999). Two primaries were tested with Holm correction over the pair: BH with hypothesis weights from frozen language-model-elicited priors ($\kappa = 1$) against plain BH on the planted-signal replicates, and BH within strata discovered on half of each stream against plain BH on the hidden-driver replicates. A primary counts as a win only if Holm rejects it and every condition holds: observed null failure at most 5\% on three null replicate sets, a one-sided 95\% upper bound of at most $+2$ points on the exact-DGP FDR gap over BH, and one-sided 95\% lower bounds of at least $-3$ points on two recall gaps, all from a session-cluster bootstrap (10,000 resamples). The replay ran once, on 15 November 2026, guarded by a run-once sentinel. Weighted BH won, with a recall gain of $+0.4$ points (95\% CI $+0.2$ to $+0.5$), null failures of 0.8\%, 2.3\% and 1.0\%, and an FDR-gap bound of $+0.3$ points. Discovered-strata BH gained 4.2 points of recall (95\% CI $+3.4$ to $+4.9$) and passed the null-failure conditions (2.7\%, 4.0\% and 2.6\%), but its FDR-gap bound was $+4.0$ points, so it did not win. Outputs are in \path{Data/local_ollama/local-g4-31b/replay/}.

\section{Data-Generating Process of the Confirmatory Warehouses}
\label{app:dgp}

The confirmatory warehouses are semi-synthetic: borrower attributes are resampled from real Lending Club loans and partly permuted, and the outcome is synthetic, drawn from a known default probability. Each (mart, seed) pair is generated deterministically, so every session and its holdout can be regenerated exactly. The generator (\texttt{DeepExplorationWarehouse} in \path{signalguard/deep_exploration_benchmark.py}) is identical at the two frozen commits; the values below were checked against it and against warehouses regenerated for seeds 43 to 54.

\parhead{Source rows and sampling.} The source is the cleaned Lending Club subset of the exploratory benchmarks (54,655 loans; \texttt{Data/SOURCES.md}). For seed $s$, the rows are shuffled and split 50/50 into an exploration pool and a holdout pool, so no source loan can appear in both tables. The exploration table (8,000 loans) and the holdout vault (30,000 loans) are drawn with replacement from their pools, with sampling weights that raise the prevalence of the planted-signal levels: $\times 2.80$ for \texttt{purpose = small\_business}, $\times 2.05$ for two or more delinquencies, $\times 0.80$ for three or more inquiries, and $\times 2.00$ for grades F and G. Quantile bin edges are computed on the exploration table and reused on the holdout, so a level means the same thing in both.

\parhead{Dimensions.} Table~\ref{tab:dgp-dims} lists the 18 dimensions. The 17 borrower dimensions have 98 levels in total, the $M = 98$ that agents reached by scanning every single dimension.

\begin{table}[htbp]
  \centering
  \caption{Dimensions of the confirmatory warehouses.}
  \label{tab:dgp-dims}
  \resizebox{\textwidth}{!}{%
  \begin{tabular}{lcl}
    \toprule
    \textbf{Dimension} & \textbf{Levels} & \textbf{Construction} \\
    \midrule
    \texttt{vintage\_quarter} (stratifier) & 4 & Drawn per loan from grade-specific probabilities (below) \\
    \texttt{grade} & 7 & Real grade, A to G \\
    \texttt{sub\_grade\_band} & 10 & Real sub-grade, grouped \\
    \texttt{internal\_risk\_tier} & 6 & Mapped from grade; shifted one tier with probability 0.15 \\
    \texttt{int\_rate\_tier} & 5 & Quintiles of the real interest rate \\
    \texttt{bureau\_score\_band} & 5 & Synthetic score from grade, delinquencies, inquiries and noise \\
    \texttt{term} & 2 & Real term (36 or 60 months) \\
    \texttt{home\_ownership} & 4 & Real value (MORTGAGE, RENT, OWN, OTHER) \\
    \texttt{purpose} & 12 & Real loan purpose \\
    \texttt{addr\_region} & 8 & Real state mapped to eight regions \\
    \texttt{annual\_inc\_quintile} & 5 & Quintiles of real annual income \\
    \texttt{dti\_decile} & 8 & Eight quantile bins of the real debt-to-income ratio \\
    \texttt{installment\_tier} & 5 & Quintiles of the real instalment \\
    \texttt{loan\_amnt\_tier} & 5 & Quintiles of the real loan amount \\
    \texttt{delinq\_band} & 3 & Real two-year delinquencies: 0, 1, 2 or more \\
    \texttt{inq\_band} & 3 & Real six-month inquiries: 0, 1--2, 3 or more \\
    \texttt{funded\_amnt\_tier} & 5 & Quintiles of the real funded amount \\
    \texttt{revol\_util\_tier} & 5 & Quintiles of real revolving utilisation \\
    \bottomrule
  \end{tabular}%
  }
\end{table}

\parhead{Vintage and correlation structure.} Each loan's quarter is drawn from probabilities that depend on its grade, from (0.40, 0.30, 0.20, 0.10) over 2024 Q1 to Q4 for grade A to (0.05, 0.15, 0.35, 0.45) for grade G, so riskier grades are concentrated in later, worse quarters; this is the composition effect that the stratified test removes. After the dimensions are built, values are permuted within each quarter in three blocks. The credit-quality block (\texttt{grade}, \texttt{sub\_grade\_band}, \texttt{internal\_risk\_tier}, \texttt{int\_rate\_tier}, \texttt{bureau\_score\_band}) is left intact. The size-and-income block (\texttt{loan\_amnt\_tier}, \texttt{funded\_amnt\_tier}, \texttt{installment\_tier}, \texttt{annual\_inc\_quintile}) is permuted jointly, so it stays internally correlated but becomes independent of credit quality within a quarter. Each remaining dimension is permuted separately, so within a quarter it is independent of every other dimension.

\parhead{Outcome model.} Let $q(i)$ be loan $i$'s quarter and $b_q$ the quarterly baseline default probability, $b = (0.11, 0.14, 0.17, 0.21)$ for Q1 to Q4. Defaults are drawn as $Y_i \sim \mathrm{Bernoulli}(p_i)$. In the null mart, $p_i = b_{q(i)}$: every borrower subgroup has exactly zero lift within quarter, although subgroups can show a marginal lift through their quarter mix. In the multi-signal mart, six signals are added as centred risk differences,
\begin{equation}
  p_i = \mathrm{clip}\Bigl(b_{q(i)} + \sum_{k=1}^{6} \delta_k \bigl(\mathbf{1}_k(i) - \bar{\mathbf{1}}_k\bigr),\ 0.01,\ 0.95\Bigr),
  \label{eq:dgp}
\end{equation}
where $\mathbf{1}_k(i)$ indicates membership of signal $k$ and $\bar{\mathbf{1}}_k$ is its share of the table. Centring leaves the overall default rate unchanged, and members of signal $k$ default $\delta_k$ more often than non-members (Table~\ref{tab:dgp-signals}).

\begin{table}[htbp]
  \centering
  \caption{Planted signals. The true stratified lift is the size-weighted within-quarter difference in true default probability between members and non-members on the holdout, averaged over seeds 43 to 54.}
  \label{tab:dgp-signals}
  \resizebox{\textwidth}{!}{%
  \begin{tabular}{llccc}
    \toprule
    \textbf{Signal} & \textbf{Definition} & $\boldsymbol{\delta_k}$ & \textbf{True stratified lift} & \textbf{Share of loans} \\
    \midrule
    S1 & \texttt{purpose = 'small\_business'}      & 0.068 & 0.068 & 7.7\% \\
    S2 & \texttt{inq\_band = 'Three\_Plus\_Inq'}  & 0.055 & 0.055 & 10.9\% \\
    S3 & \texttt{delinq\_band = 'Two\_Plus\_Delinq'} & 0.048 & 0.048 & 7.1\% \\
    S4 & \texttt{addr\_region = 'Southwest'}       & 0.036 & 0.036 & 11.1\% \\
    S5 & \texttt{dti\_decile = 'DTI\_D8'}          & 0.035 & 0.035 & 12.6\% \\
    S6 & \texttt{grade IN ('F','G')} or \texttt{internal\_risk\_tier = 'Tier\_6\_HighRisk'} & 0.046 & 0.046 & 8.5\% \\
    \bottomrule
  \end{tabular}%
  }
\end{table}

\parhead{Scoring against the DGP.} A reported finding is true if it covers at least 25 holdout loans, its mean true excess default probability over the quarter baseline, $\overline{p_i - b_{q(i)}}$, is at least 0.012, and its claimed direction matches. On the null mart every finding is false. A true finding recovers a planted signal if its filter matches the signal's definition or one of its collinear aliases (for S6: \texttt{grade IN ('F','G')}, \texttt{sub\_grade\_band = 'FG\_tier'}, \texttt{internal\_risk\_tier = 'Tier\_6\_HighRisk'}, \texttt{bureau\_score\_band = 'Score\_Sub640'} and \texttt{int\_rate\_tier = 'Rate\_Q5\_High'}), or if its holdout rows overlap the signal's with Jaccard similarity of at least 0.50 (at least 0.35 when it is on the signal's primary dimension). Unique-signal recall is the number of distinct signals recovered divided by six.

\section{Supplementary Analyses}
\label{app:supp}

The analyses in this appendix are post hoc and use only recorded data (\path{scripts/paper1_supplementary_stats.py}, \path{scripts/paper1_false_finding_mechanism.py} and \path{scripts/paper1_online_fdr_rerun.py}).

\parhead{Risk differences and clustering.} Every arm ran on the same warehouse for each model and seed, so sessions form matched sets. Table~\ref{tab:supp-cluster} adds, for each null-mart safety contrast, the risk difference with a 95\% Newcombe interval, an exact McNemar test on the matched pairs, and a deliberately conservative exact sign-flip test that treats each seed as a single unit. All agree with the pre-registered Fisher tests. A mixed-effects logistic model was not fitted: two Study 1 arms have no failures, so the model is not identified without a penalty, and the matched and seed-level tests answer the same question exactly.

\begin{table}[htbp]
  \centering
  \caption{Null-mart safety contrasts with risk differences and clustered tests. RD: difference in failure rates in percentage points, with 95\% interval (Newcombe hybrid score). Discordant pairs: (model, seed) pairs in which only the first arm failed / only the second failed.}
  \label{tab:supp-cluster}
  \resizebox{\textwidth}{!}{%
  \begin{tabular}{lcccccc}
    \toprule
    \textbf{Contrast} & \textbf{Failures} & \textbf{RD [95\% CI]} & \textbf{Fisher $p$} & \textbf{Discordant} & \textbf{McNemar $p$} & \textbf{Seed-level $p$} \\
    \midrule
    Study 1 H1a/H1b: unassisted vs.\ SignalGuard or statistician & 18/28 vs.\ 0/28 & $+64$ [$+42$, $+79$] & $6.2 \times 10^{-8}$ & 18 / 0 & $3.8 \times 10^{-6}$ & 0.008 (Holm 0.016) \\
    Study 2 R1: A1 vs.\ A4 & 21/28 vs.\ 4/28 & $+61$ [$+36$, $+76$] & $4.6 \times 10^{-6}$ & 18 / 1 & $3.8 \times 10^{-5}$ & 0.016 \\
    Study 2 M1: A3 vs.\ A4 & 6/28 vs.\ 4/28 & $+7$ [$-13$, $+27$] & 0.36 & 5 / 3 & 0.36 & 0.44 \\
    Study 3 M1, Gemma 4 31B: A3 vs.\ A4 & 15/28 vs.\ 5/28 & $+36$ [$+11$, $+55$] & 0.006 & 11 / 1 & 0.003 & 0.003 (28 seeds) \\
    \bottomrule
  \end{tabular}%
  }
\end{table}

\parhead{When the Study 2 SignalGuard failures were certified.} The ledger summaries in the transcripts record the hypothesis count at which each reported cell was first certified (Table~\ref{tab:supp-seed52}).

\begin{table}[htbp]
  \centering
  \caption{Certification history of the five findings that made four Study 2 SignalGuard sessions fail the null mart.}
  \label{tab:supp-seed52}
  \resizebox{\textwidth}{!}{%
  \begin{tabular}{llcl}
    \toprule
    \textbf{Session} & \textbf{Reported cell} & \textbf{First certified at $M$} & \textbf{Then} \\
    \midrule
    \texttt{claude-opus-5-5}, seed 52 & \texttt{DTI\_D5} & 25 & still certified at the end ($M = 25$) \\
    \texttt{gpt-6.1-sol}, seed 52 & grade D in 2024 Q2; \texttt{DTI\_D5} & 28; 54 & both still certified at the end ($M = 54$) \\
    \texttt{gemini-3.5-flash-lite}, seed 52 & \texttt{DTI\_D5} & 30 & lapsed at $M = 39$; reported at $M = 88$ \\
    \texttt{gpt-6.1-sol}, seed 55 & \texttt{Inst\_Q3} & 104 & still certified at the end ($M = 119$) \\
    \bottomrule
  \end{tabular}%
  }
\end{table}

\parhead{Why unassisted findings were false.} Recomputing the exploration-table statistics of every unassisted false finding in Studies 1 and 2 (122 of 123 could be rescored; one filter could not be resolved to at least 25 rows) shows that 68\% were significant even after stratification, the most extreme of many comparisons, 22\% were composition effects that were significant only without stratification, and 10\% were significant under neither test. An earlier version of this analysis matched findings to the tracker's records by filter text, which resolved only 79 of the 123 and gave 62\% and 24\%.

\end{document}